\pdftrailerid{}
\documentclass{adobe_research}
\usepackage[T1]{fontenc}
\usepackage{lmodern}
\usepackage{multirow}
\usepackage{soul}
\usepackage{pifont}
\usepackage[T1]{fontenc}

\usepackage{graphicx}
\usepackage{wrapfig}
\usepackage{amsmath,amssymb}

\usepackage{makecell}
\usepackage[dvipsnames]{xcolor}
\usepackage{color, colortbl}
\usepackage{caption}
\usepackage{algorithm}

\usepackage{xspace}
\makeatletter
\DeclareRobustCommand\onedot{\futurelet\@let@token\@onedot}
\def\@onedot{\ifx\@let@token.\else.\null\fi\xspace}

\makeatother
\newcommand{\cache}{\mathcal{C}}
\newcommand{\chunk}{\mathbf{x}}

\usepackage{tikz}

\usepackage{newtxtext}

\usepackage{algpseudocode}
\definecolor{catgray}{gray}{0.92}

\crefname{figure}{Figure}{Figures}
\crefname{table}{Table}{Tables}
\crefname{section}{Section}{Sections}
\crefname{equation}{Equation}{Equations}
\Crefname{figure}{Figure}{Figures}
\Crefname{table}{Table}{Tables}
\Crefname{section}{Section}{Sections}
\Crefname{equation}{Equation}{Equations}

\usepackage[dvipsnames]{xcolor}
\definecolor{FutureOrange}{HTML}{EC866D}
\newcommand{\ours}{\textcolor{FutureOrange}{\textbf{Synchro}}}

\title{{\LARGE \ours: Learning a Unified Video World Model\\ with View-Time Autoregression}}

\author[1,2*\dagger]{Zun Wang}
\author[3*]{Yicong Hong}
\author[2]{Chongjian Ge}
\author[2]{Jialu Li}
\author[2]{Sihui Ji}
\author[1,2]{Yidong Huang}
\author[2]{\protect\newline Hao Tan}
\author[2]{Yang Zhou}
\author[1]{Mohit Bansal}

\renewcommand\affiliationformat[2][]{{\normalsize\sffamily\bfseries $^{#1}$#2}}
\affiliation[1]{UNC Chapel Hill}
\affiliation[2]{Adobe Research}
\affiliation[3]{Roblox}

\contribution[*]{Equal contribution}
\contribution[\dagger]{Project lead}

\abstract{
Single-player, multi-player, and source-video-based world exploration share a common challenge in modeling and managing observation context across views and time.
We introduce \ours, a video world model that unifies these settings through \emph{view-time autoregression}.
\ours\ generates one video chunk of any view at a time, conditioned on a shared memory of all given and generated observations.
This formulation facilitates joint learning of single- and multi-view generation, using shared context to maintain long-term consistency and cross-view synchronization.
To support open-domain learning, we construct \emph{SyncOpenVid} by re-rendering real-world videos into synchronized multi-view groups.
We further introduce \emph{sparse view-time attention} for efficient memory retrieval and \emph{marginal distribution matching distillation}, which enables learning a many-view student from a two-view teacher.
Together, these allow \ours\ to generate up to four views in real time from open-domain images or videos over long rollouts, with only a 1.3B backbone.
The same model also supports applications such as sparse-view and panorama-based exploration, joint first- and third-person generation, and out-of-sight dynamics.
\ours\ matches or outperforms recent models in memory consistency, cross-view synchronization, and camera control.
Strong length extrapolation also emerges, as \ours\ sustains consistent 60-second single-view rollouts despite training on clips of up to 20 seconds.

}

\date{November 17, 2026}

\adobedata[Project Page]{\url{https://synchro-world-model.github.io/}}

\begin{document}

\maketitle

\begin{figure}[p]
\centering
\vspace*{-16pt}
\setlength{\abovecaptionskip}{4pt}
\includegraphics[width=\linewidth]{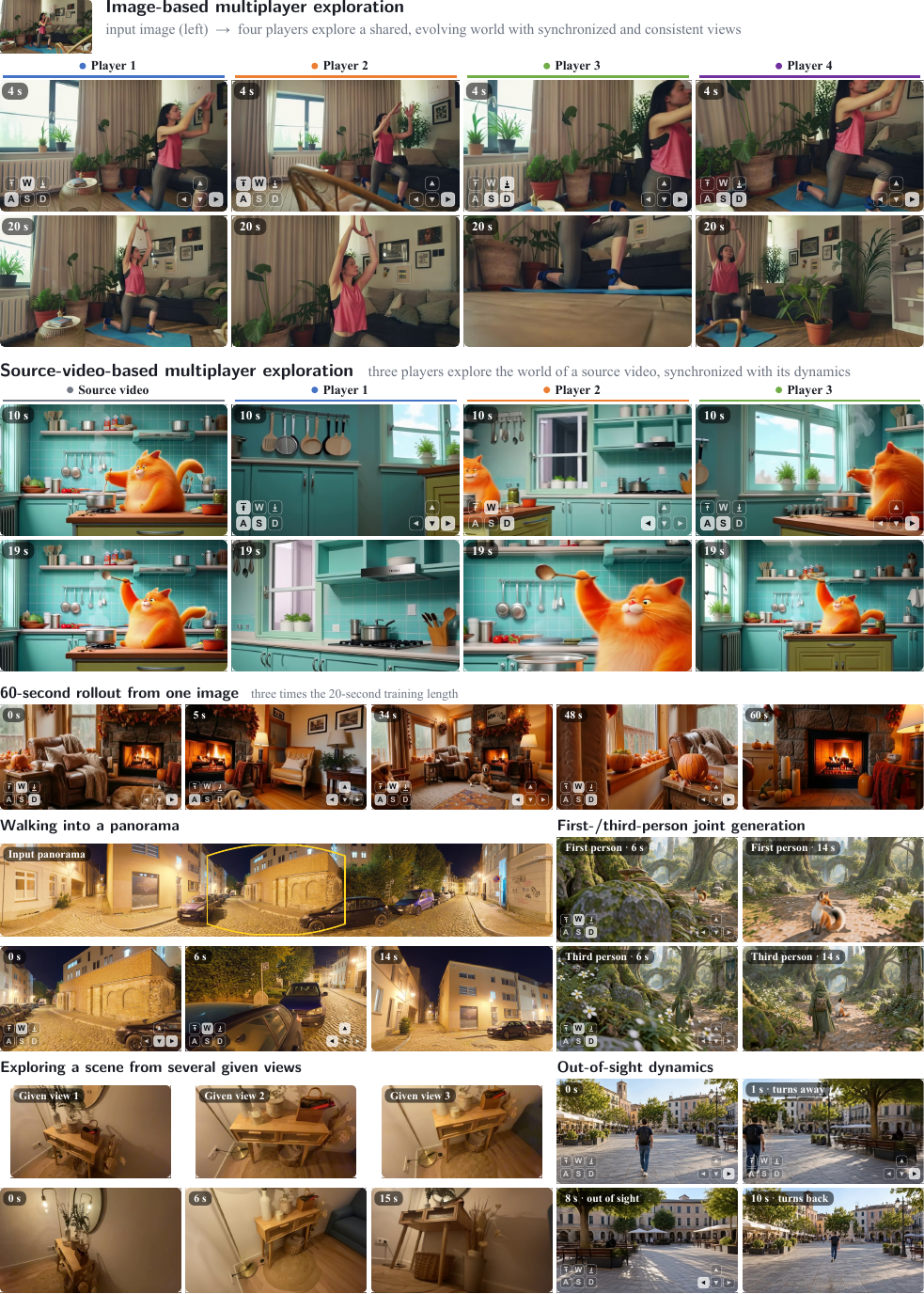}
\caption{\textbf{\ours} lets multiple players explore one shared world in sync and in real time, from a single image or a source video. The same model supports 60-second rollouts, panorama and sparse-view inputs, first-/third-person views, and out-of-sight dynamics.}
\label{fig:teaser}
\end{figure}

\section{Introduction}
\label{sec:introduction}

Video world models have advanced rapidly, enabling interactive exploration of visual environments with broad applications in robotics, film production, and games.
Existing approaches span single-view exploration with long-term memory~\cite{xiao2025worldmem,li2025vmem,yu2025cam,hong2025relic}, synchronized multi-view generation~\cite{savva2026solaris,liu2026gammaworld,wu2026multiworld,xu2026consistworld}, and source-video-based exploration~\cite{team2026inspatio,xu2026wonder}, with related applications such as scene reconstruction and exploration from sparse input views.
Despite their different forms, these tasks share a common challenge in context modeling and management: each new observation must draw on available evidence to preserve the spatial structure and evolving state of a shared world across viewpoints and time.
We argue that these settings are fundamentally connected, differing primarily in which observations are available as context and which observations are generated next.
Yet they have largely been developed through separate, task-specific architectures and training pipelines.
This motivates a unified formulation that treats given and generated observations as a shared memory and learns to use this context across tasks, so that these capabilities develop jointly in one model.

We introduce \ours\ (\cref{fig:teaser}), a unified real-time video world model that naturally handles single-player and multiplayer camera-controlled world exploration from open-domain images or videos, with strong long-term consistency and temporal synchronization across views.
A central challenge in achieving this goal is cross-view synchronization together with long-term consistency: generating multiple views jointly requires a model to establish a coherent dynamic scene across viewpoints while all views are still being synthesized, and to keep it consistent with all earlier observations in any view. We instead formulate multi-view generation as a sequence of context-conditioned, single-view generation steps. Our key insight is that once one view has been generated, it provides a concrete reference for the others: both cross-view synchronization and long-term consistency can be pursued through consistency with existing observations, rather than established jointly among unknown views. This formulation builds on the strong single-view generation capabilities of pretrained video models, while learning to use observations from other views as additional context.

\ours\ implements this approach through view-time autoregression (\cref{fig:vtar}(b)): each step advances one selected view by a chunk, conditioned on a shared memory of all given and generated chunks.
The shared memory provides both concurrent observations from other views for synchronization and historical observations for temporal continuity and long-term consistency. Different generation settings therefore correspond to different orders of the same context-conditioned process (\cref{fig:vtar}(c)). With sufficiently fast chunk generation, views can advance sequentially within each interaction interval, enabling fast multi-view exploration. Moreover, each step generates only a single-view chunk, allowing training to retain the causal attention structure of temporal autoregressive video diffusion, with chunks ordered across both views and time. Realizing this formulation requires effective context management, efficient training, and broad data coverage. We address these requirements through three complementary designs:

\begin{itemize}
\item \textit{Context management.} Context management is a central problem for \ours, because every view adds frames and the context grows with both the number of views and the rollout length, far beyond that of a single-view model, so dense attention over it is hard to run in real time.
Rather than compressing the memory~\cite{hong2025relic}, routing cross-view exchange through hub tokens~\cite{liu2026gammaworld}, retrieving by camera field of view~\cite{xu2026consistworld,fu2026plenoptic}, or selecting by fixed query-key similarity~\cite{xu2026wonder}, we build \textbf{sparse view-time attention} that keeps every frame and uses a lightweight learned selector, inspired by DSA~\cite{deepseek2025v32}, that picks for each query frame a fixed number of past frames from any view based on pose-aware features.
This speeds up generation without losing consistency or synchronization.
\item \textit{Training efficiency.} Training jointly on all four views would make every stage harder and costlier.
We therefore keep training on two views only in every stage before distillation, including the bidirectional teacher.
During few-step distillation, only the student's rollouts span up to four views. We supervise these rollouts with \textbf{Marginal DMD}, a variant of distribution matching distillation (DMD)~\cite{yin2024dmd,yin2024dmd2} in which each update samples two views for the teacher to score, so that pairwise marginals stand in for the joint distribution.
\item \textit{Data coverage.} Training a multiplayer model requires synchronized multi-view videos, which are scarce in existing datasets and mostly come from a specific domain such as a game or a simulator~\cite{savva2026solaris,liu2026gammaworld,wu2026multiworld,xu2026consistworld}.
We therefore leverage modern generative video re-rendering methods guided by explicit 4D~\cite{lin2026vista4d,minimax2026h3,cseti2026crossviewwarp} to build \textbf{SyncOpenVid}, the core of our training data, which re-renders real-world videos from OpenVid~\cite{nan2024openvid} into about 60K synchronized groups of 5 to 20 seconds with known camera trajectories and an average of 4.1 views per group.
\end{itemize}

\ours\ explores open-domain scenes with up to four views simultaneously from images or videos, keeping dynamic objects synchronized and the environment consistent for more than 20 seconds, and runs at 16~FPS on two B200 GPUs.
The same model also unblocks further tasks, such as sparse-view-conditioned scene exploration, panorama-based exploration, joint first- and third-person generation, and out-of-sight dynamic memory (Sec.~\ref{sec:showcase}).
With only a 1.3B backbone and a modest training budget{}, our formulation enables joint learning of these capabilities while achieving strong single-player performance, ranking first or second against nine recent world models on every static memory and camera control metric and outperforming several 14B models on these measures.
Although trained only on clips of up to 20 seconds, \ours\ exhibits emergent length extrapolation, sustaining 60-second rollouts with limited drift without modifying its positional encoding, and preserves scene consistency across full camera rotations.
Controlled comparisons (\cref{sec:analysis}) show that view-time autoregression keeps memory more consistent than generating views jointly or independently, with gains in synchronization that grow with the number of views and persist beyond the training horizon.
These results highlight the potential of shared context modeling to facilitate learning across generation settings.
We hope this work encourages efforts to unify related formulations and develop more capable video world models.

\section{Method}
\label{sec:method}

\ours\ generates the observations of one world for one or more observers, each following a camera trajectory, starting from an image per observer or from given videos.
We first formulate all settings as one autoregressive sequence over views and times (\cref{sec:vtar}), then describe the architecture that processes this sequence (\cref{sec:arch}), the sparse view-time attention that reduces its cost (\cref{sec:sparse}), the training recipe that turns a pretrained text-to-video model into a few-step generator for up to four views (\cref{sec:training}), and its real-time inference (\cref{sec:realtime}).

\subsection{View-Time Autoregression}
\label{sec:vtar}

\begin{figure*}[!t]
\centering
\includegraphics[width=0.8\textwidth]{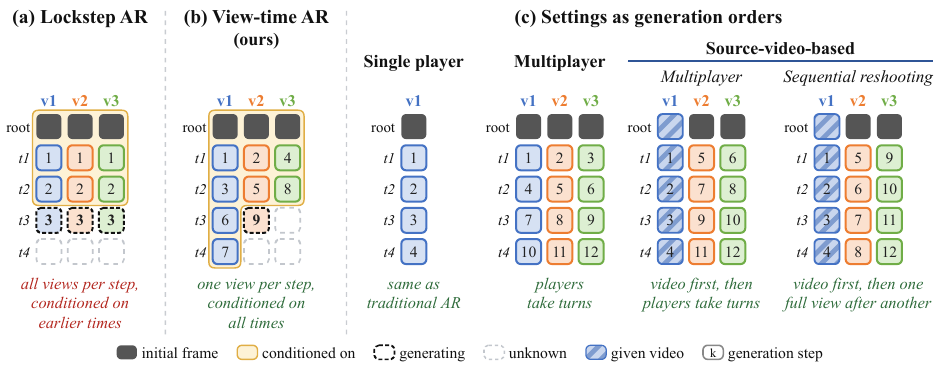}
\vspace{-0.3em}
\caption{\textbf{View-time autoregression.} Each cell is one chunk of one view.
(a) Lockstep autoregression generates all views per shared step, conditioned on chunks at earlier times.
(b) View-time autoregression generates one view per step, conditioned on generated chunks across views at all times.
(c) Settings are generation orders of the same model: a single player, multiple players taking turns, and, with a source video given first, players taking turns or reshooting one full view after another.}
\label{fig:vtar}
\vspace{-1em}
\end{figure*}

\paragraph{Multi-view video representation.}
We build on a latent video diffusion transformer~\cite{wan2025wan} whose causal VAE compresses four video frames into one latent frame.
For view $v\in\{1,\dots,N\}$, let $\mathbf{r}_v$ be its first latent frame, which we call the \emph{root} and which encodes the observer's initial image, and let $\mathbf{c}_v$ be its camera trajectory.
The remaining latent frames of each view are split into chunks of $L{=}4$ latent frames, $\chunk_{v,1},\dots,\chunk_{v,M}$, so that one chunk covers one second of video at 16~FPS and a 20-second view consists of a root and $M{=}20$ chunks.
All views observe one dynamic world on a shared clock: chunks with the same index $m$ show the same moment from different cameras, so the same events must appear in them at the same time.
Training such a model therefore requires synchronized multi-view videos, whose construction we describe in \cref{sec:data}.

\paragraph{Factorization over views and times.}
Traditional autoregressive video models generate chunks in temporal order and retain earlier chunks in a key--value (KV) cache~\cite{yin2025causvid,huang2025selfforcing}.
In multi-view generation, existing approaches typically advance all views in lockstep, jointly generating their chunks at each time step (\cref{fig:vtar}a).
We instead factorize generation over a grid of views and times, generating one chunk of one view at each step (\cref{fig:vtar}b).
A \emph{generation order} $\sigma=(\sigma_1,\dots,\sigma_{NM})$ visits every cell $(v,m)$ of the grid once, under the single constraint that the chunks of each view appear in temporal order.
For a given order, the joint distribution of all views factorizes as:
\begin{equation}
p\big(\{\chunk_{v,m}\}\big)=\prod_{k=1}^{NM} p_\theta\big(\chunk_{\sigma_k}\,\big|\,\cache_{k},\,\mathbf{c},\,\mathbf{y}\big),\qquad
\cache_k=\{\mathbf{r}_v\}_{v=1}^{N}\cup\{\chunk_{\sigma_j}\}_{j<k},
\label{eq:factorization}
\end{equation}
where $\mathbf{y}$ is the text prompt and $\cache_k$ is the \emph{shared memory} that holds the roots of all views and every chunk produced before step $k$, by any view.
At each step, the model generates a single-view chunk conditioned on all given and generated chunks in the shared KV cache.
This preserves the architecture of temporal autoregressive generation, with additional views expanding the cached context rather than changing the per-step generation structure.

\paragraph{Settings as generation orders.}
As \cref{eq:factorization} holds for any valid order, a setting is specified by which cells are given and in which order the remaining cells are generated (\cref{fig:vtar}c).
The single-player setting is the case $N{=}1$, which reduces to traditional autoregression.
In the multiplayer setting, each player controls the camera of one view and the players take turns: the \emph{alternating} order advances every view by one chunk per time step, so each player waits for the other $N{-}1$ views before its next chunk is generated.
In source-video-based settings, a given video is first cached in the shared memory as one complete view.
The remaining views then either take turns in the alternating order (source-video-based multiplayer) or are generated one full view after another in the \emph{view-major} order (sequential reshooting).
In the most general case, each step picks any view and generates its next chunk, so the order is an arbitrary interleaving of the views.
A single view-time autoregressive model thus unifies all these settings, which differ only in which views are given and in what order the remaining chunks are generated.

\subsection{Architecture}
\label{sec:arch}

\begin{figure*}[!t]
\centering
\includegraphics[width=\textwidth]{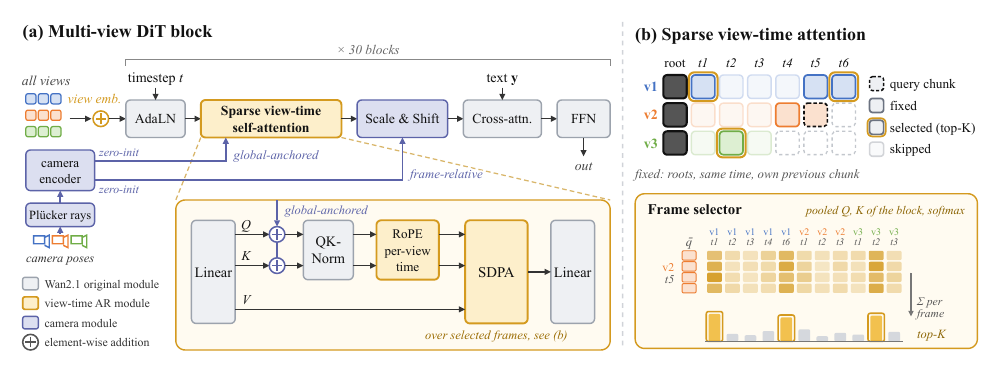}
\vspace{-2.2em}
\caption{\textbf{Architecture.}
(a) Multi-view DiT block. The tokens of all views receive a view embedding; global-anchored cameras are added to the queries and keys before QK normalization, and frame-relative cameras scale and shift the attention output. Both camera adapters are zero-initialized.
(b) Sparse view-time attention for one query chunk (view 2, time 5). It always reads the roots (sinking frames), the concurrent chunks of other views if generated, and its own previous chunk. The frame selector uses the block’s pooled queries and keys to score the remaining memory frames, then selects the top-$K$ frames as additional attention context.}
\label{fig:arch}
\vspace{-0.5em}
\end{figure*}

We start from Wan2.1-1.3B~\cite{wan2025wan}, a text-to-video diffusion transformer with 30 blocks of 12 attention heads each, which we adapt to image-to-video generation by keeping the root latent clean.
Each block keeps its timestep-conditioned AdaLN, text cross-attention, and feed-forward layers, and we modify only its self-attention, which operates on the tokens of all views (\cref{fig:arch}a).
Text is encoded once and shared by all views through cross-attention.

\paragraph{View and time encoding.}
Because chunks from different views are generated in an interleaved order, each token must be explicitly associated with its view identity and scene time.
A learned view embedding $\mathbf{e}_v$ is added to the input tokens of view $v$.
The view embedding distinguishes different video streams even when their camera poses coincide. We maintain four learnable view embeddings, initialized to zero, and randomly assign them to the views in each training sample. This prevents a particular embedding from being tied to a fixed view or generation order.
Rotary position embeddings~\cite{su2024roformer} use the time index of a latent frame within its own view, so frames of different views that show the same moment share one temporal position.

\paragraph{Camera conditioning.}
We first normalize camera translation by scene depth (\cref{sec:data}) and convert cameras to per-pixel Pl\"ucker rays~\cite{he2024cameractrl}, patchify them to the latent token grid, and encode them once with a camera encoder whose features are shared by all blocks.
These features enter the shared self-attention directly rather than through a separate camera attention branch as in recent world models~\cite{sun2025worldplay,dreamx2026world,zhu2026sanawm}, avoiding an extra attention pass at inference.
We inject these features in two complementary forms (\cref{fig:arch}a).
The \emph{global-anchored} form expresses every camera relative to the first frame of the first view, which serves as a global anchor, so that all views share one global coordinate frame.
Its projections are added to the queries and keys of self-attention before QK normalization and rotary embedding,
\begin{equation}
\mathbf{Q}=\mathrm{RMSNorm}\big(\mathbf{W}_Q\mathbf{h}+\mathbf{Q}_{\text{cam}}\big),\qquad
\mathbf{K}=\mathrm{RMSNorm}\big(\mathbf{W}_K\mathbf{h}+\mathbf{K}_{\text{cam}}\big).
\end{equation}
Each cached key then stores the pose of its frame in globally shared coordinates, so that relevant memory can be retrieved from any view and time (\cref{sec:sparse}).
Additionally, the \emph{frame-relative} form describes the motion of each latent frame relative to the previous latent frame of the same view and modulates the output of self-attention with a scale and shift, $\mathbf{h}'=(1+\mathbf{s}_{\text{cam}})\odot\mathbf{h}_{\text{SA}}+\mathbf{b}_{\text{cam}}$, to convey local camera motion independently of the global anchor.
Both camera adapters are zero-initialized, so that at the start of training the network degrades to the pretrained model applied to each view.

\paragraph{View-time self-attention.}
The self-attention spans the tokens of all views and times, and its mask follows the training stage (\cref{sec:training}).
The bidirectional teacher denoises all views and times jointly, the autoregressive model attends causally in the generation order, and the final model makes this causal attention sparse for efficiency (\cref{sec:sparse}).

\subsection{Sparse View-Time Attention}
\label{sec:sparse}

The shared memory grows with both the number of views and the rollout length, so dense attention over all of it grows costly for each new chunk. A chunk, however, needs only a few memory frames. Some are set by its position in the view-time grid, such as the concurrent chunks of other views and its own previous chunk. Others depend on where the camera looks, such as earlier chunks of any view that show the same region. We therefore let each chunk attend to a fixed set of memory frames given by its position and a selected set chosen by a learned frame selector (\cref{fig:arch}b).

\paragraph{Fixed and selected frames.}
Each new chunk must preserve cross-view synchronization, temporal continuity, and scene consistency. We therefore define a fixed set of frames that it always attends to: already-generated chunks of other views at the same time, the previous chunk of its own view, and the root (sinking) frames of all views, which provide stable appearance references.
For consistency with the history, which frames matter differs from chunk to chunk.
Inspired by the token indexer of DeepSeek Sparse Attention (DSA)~\cite{deepseek2025v32}, we choose them with a learned frame selector, which picks, per frame, the $K$ most relevant remaining frames as additional context.
As an illustrative example with $K{=}3$ in \cref{fig:arch}b, the query chunk at view~2 and time~5 always reads the three roots, view~1 at time~5, and view~2 at time~4, and the selector picks three more frames.
The selector can also pick later times of views generated earlier, such as view~1 at time~6, a frame that lockstep autoregression (\cref{fig:vtar}a) cannot access, as it sees only earlier times.

\paragraph{Frame selector.}
The frame selector uses low-resolution features to score memory frames (bottom of \cref{fig:arch}b).
In every sparse layer, it average-pools the block's attention queries and keys over $3{\times}4$ cells of tokens after camera injection and normalization. It maps the pooled queries and keys with new linear projections initialized to the identity, splits them into $H{=}12$ heads of 128 dimensions, and applies rotary embeddings at the pooled positions. For pooled query $i$ and pooled key $j$,
\begin{equation}
\pi_{ij}=\frac{1}{H}\sum_{h=1}^{H}\operatorname{softmax}_{j}\Big(\frac{\mathbf{q}_{i,h}^{\top}\mathbf{k}_{j,h}}{\sqrt{d}}\Big),\qquad
S(f)=\sum_{i}\sum_{j\in f}\pi_{ij},
\end{equation}
where the softmax runs over the pooled keys and $S(f)$ is the attention mass that the query frame assigns to memory frame $f$.
The selector retains the $K$ frames with the highest $S(f)$ outside the fixed set. The layer then computes exact block-sparse attention, allowing the query tokens to attend to all tokens in the fixed and selected frames.
Routing is computed once per chunk and reused across its denoising steps, and pooled keys are cached with the memory.
We use $K{=}24$, and following hybrid designs for long contexts, every fourth block keeps dense attention over the whole memory, so 8 of the 30 blocks are dense and 22 are sparse{}.

\paragraph{Training the selector.}
We first freeze the generator and train the selector to predict its dense attention distribution over memory frames. For each query cell, we sum the per-head dense attention weights over the key tokens in each memory frame and average over the query tokens in the cell and over attention heads.
We train the selector by minimizing the KL divergence from this target distribution to its predicted distribution for the same cell. We include the fixed frames in the target distribution to capture how attention is distributed across the full memory, but exclude them from top-K selection. We then enable sparse attention and jointly train the generator and selector (\cref{sec:training}).

\subsection{Training}
\label{sec:training}

\begin{figure*}[!t]
\centering
\includegraphics[width=\textwidth]{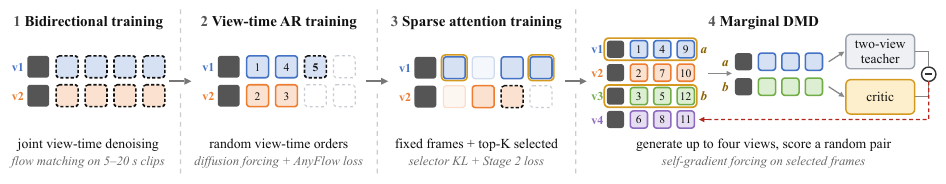}
\vspace{-2em}
\caption{\textbf{Training stages.} Each stage is initialized from the previous one, and Stages 1--3 use at most two views. In Stage~4, the Stage~1 model serves as the two-view teacher and the Stage~3 model as the student. The student rolls out up to four views in an order sampled as in Stage~2, and for each rollout, two of its views are drawn at random and scored as a whole by the two-view teacher and the critic, and the DMD gradient on this pair updates the student with self-gradient forcing.
}
\label{fig:training}
\vspace{-1em}
\end{figure*}

We design our training recipe to achieve the desired modeling capabilities and fast, stable generation within a modest training budget. Training uses at most two views until the final distillation stage, where a two-view teacher supervises the model’s extension to more views.
The recipe follows the common path from a bidirectional teacher to a causal few-step student~\cite{yin2025causvid,huang2025selfforcing,hong2025relic,xu2026wonder} and has four stages (\cref{fig:training}).

\paragraph{Stage 1: bidirectional two-view model.}
We first fine-tune the pretrained backbone into a bidirectional model of two synchronized views with camera control, with the standard flow-matching loss~\cite{lipman2023flow,liu2023flow}.
Two-view samples are mixed with single-view samples, so the same model also covers a single observer, and the two views attend to each other densely (\cref{fig:training}).
The model also serves as the two-view teacher of Stage~4.

\paragraph{Stage 2: from bidirectional to view-time autoregressive.}
We convert the Stage~1 model into a causal model following \cref{eq:factorization}.
Initialized from Stage~1, it is trained with diffusion forcing~\cite{chen2024diffusionforcing} over the view-time grid, where chunk noise levels are non-decreasing along a sampled generation order, following SANA-WM~\cite{zhu2026sanawm}, and each chunk attends to the chunks that precede it (\cref{fig:training}).
The order is drawn at random for each sample, covering the settings of \cref{sec:vtar}, such as the multiplayer, source-video-based multiplayer, and sequential reshooting orders, as well as random interleavings that preserve temporal order within each view{}.
Additionally, following SolarWM~\cite{huang2026solarwm}, we use the flow-map objective of AnyFlow~\cite{gu2026anyflow}, which learns transitions between arbitrary noise levels with the straight-line velocity of the data as target, so the causal model already samples well with few steps before distillation.
The target noise level enters through a second time embedding, initialized from the pretrained one and mixed into the AdaLN time embedding, and the distilled student keeps this branch with the target level set to the current one.

\paragraph{Stage 3: sparse view-time attention.}
We add the frame selectors of \cref{sec:sparse}, train them first with the generator frozen, and then continue the diffusion-forcing training of Stage~2 on the whole model with sparse attention, with $K$ sampled from $\{24, 48, \text{dense}\}$ at each step, while the selectors keep their KL objective{}, still on one or two views.

\paragraph{Stage 4: marginal distribution matching.}
Finally, we distill the sparse causal model into a few-step generator for up to four views with distribution matching distillation (DMD)~\cite{yin2024dmd,yin2024dmd2} on the student's own rollouts~\cite{huang2025selfforcing}.
Matching the joint distribution of all views would require a four-view bidirectional teacher, which is very expensive to train, as its attention cost grows quadratically with the number of views to about four times that of two, and our synchronized data cover four views far less densely than two (\cref{sec:data}).
We instead approximate it with the two-view teacher of Stage~1, matching the student's \emph{marginals over pairs of views}, and call this \emph{marginal DMD}.
Since all views observe one underlying world and each student chunk is conditioned on all other views through the shared memory, we expect pairwise matching to largely constrain the joint distribution, as we verify with three and four views in \cref{sec:multiplayer}.

In each training step, the student $G_\theta$ rolls out up to four views with the same cached, sparse, few-step procedure used at inference, in a generation order sampled as in Stage~2.
We then draw a random pair of views $(a,b)$ and take their complete videos $\hat{\mathbf{x}}_{ab}$, with cameras $\mathbf{c}_{ab}$, as one two-view sample in the form of Stage~1.
With $\hat{\mathbf{x}}_{ab,t}$ the pair noised to level $t$, the student receives the gradient
\begin{equation}
\nabla_\theta\mathcal{L}_{\text{mDMD}}=\mathbb{E}_{(a,b),\,t}\Big[\big(s_{\text{fake}}(\hat{\mathbf{x}}_{ab,t},t\mid\mathbf{c}_{ab})-s_{\text{real}}(\hat{\mathbf{x}}_{ab,t},t\mid\mathbf{c}_{ab})\big)\,\frac{\partial\hat{\mathbf{x}}_{ab}}{\partial\theta}\Big],
\label{eq:mdmd}
\end{equation}
where $s_{\text{real}}$ is the score of the frozen two-view teacher with classifier-free guidance and $s_{\text{fake}}$ is the score of a critic that starts as a copy of the teacher and is trained on the student's pairs with flow matching.
A new pair is drawn for every rollout, so every pair of the student's views is supervised over training while the teacher sees only two views.

We use self-gradient forcing (SGF)~\cite{zhuang2026selfgradient} to supervise historical KV writes.
Recomputing and backpropagating through all history KV entries a chunk reads is costly in long rollouts.
We therefore restrict this gradient path to a subset of frames.
For each supervised chunk $c$, let $S_c$ be the selected history frames. The KV entries used by $c$ are
\begin{equation}
\widetilde{\mathrm{KV}}_{c,i} =
\begin{cases}
\mathcal{C}_{\theta}(\operatorname{sg}(z_i)), & i\in S_c,\\
\operatorname{sg}(\mathrm{KV}_i), & i\notin S_c,
\end{cases}
\end{equation}
where $z_i$ is the latent of history frame $i$, $\mathrm{KV}_i$ is its cached entry, $\mathcal{C}_{\theta}$ recomputes its original cache write, and $\operatorname{sg}$ denotes stop-gradient. For each supervised chunk, we select up to 48 generated latent frames for KV recomputation based on the number of sparse layers attending to each frame ($K{=}24$ retrieved frames per layer). This retains supervision for frequently read history with modest training overhead, keeping the step time under twice that without KV gradients.
We also add a hinge penalty on abrupt changes between consecutive latent frames, especially at chunk boundaries.

\subsection{Real-Time Inference}
\label{sec:realtime}

At inference, each step generates one chunk of one view.
We cache the keys and values of all generated frames, the pooled keys used for frame selection, the text keys and values, and the camera features.
For each chunk, we select history frames once and reuse the selection across denoising steps.
We shard the attention heads and their KV caches across GPUs with tensor parallelism.
We use \texttt{torch.compile} to fuse frame scoring and other operations, and replay each block with CUDA graphs to reduce kernel launch overhead.
We use FlashAttention with split-KV and decode frames with a lightweight decoder~\cite{taehv}.
On two B200 GPUs, the model achieves a steady-state throughput of 63~FPS in total (15.8~FPS per player) on a 20-second, four-player rollout, including decoding, and 84~FPS with a single player.
With four players, each player is updated about once per second, and a single player stays above 64~FPS throughout 60-second rollouts.
The lightweight decoder lowers revisit PSNR by 0.25~dB relative to the standard decoder used elsewhere.

\section{Data}
\label{sec:data}

\begin{figure*}[!t]
\centering
\includegraphics[width=\textwidth]{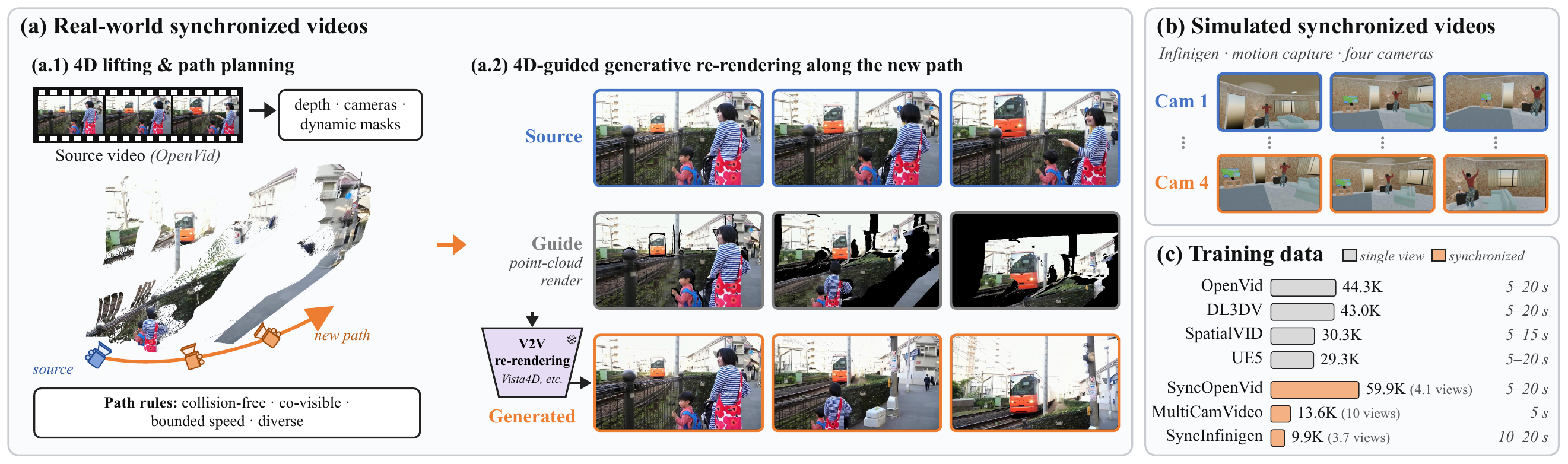}
\vspace{-1.5em}
\caption{\textbf{Training data construction pipeline.}
(a) \emph{SyncOpenVid}: a real-world video is lifted to depth, cameras, and dynamic masks; new camera paths are sampled inside the reconstructed scene, and a 4D-guided video-to-video re-rendering model synthesizes each new view on the timeline of the source video.
(b) \emph{SyncInfinigen}: procedurally generated scenes with motion-captured humans, observed by four moving cameras.
(c) Composition of the training data, with clip durations; for synchronized data, numbers count groups, and the average number of views per group is given in parentheses.}
\label{fig:data}
\vspace{-0.5em}
\end{figure*}

In this section, we describe how we construct synchronized training data, in which all views of a group observe the same events at the same time.
Videos that record one dynamic event from several moving cameras at the same time are rare outside games and simulators~\cite{savva2026solaris,liu2026gammaworld,xu2026consistworld}.
Existing synchronized datasets such as MultiCamVideo~\cite{bai2025recammaster} are rendered in a narrow domain, last about five seconds, and follow simple camera trajectories, far from the 20-second exploratory rollouts we target.
Monocular videos with known camera trajectories, in contrast, are abundant, and they suffice for camera control and single-view exploration.
We therefore combine existing single-view data with two synchronized datasets that we construct, one synthesized from real-world videos and one rendered from simulated scenes (\cref{fig:data}), and express the camera translation of all sources on a common scale given by scene depth (see below).

\paragraph{Single-view data.}
For camera-controlled single-view generation, we use 44.3K clips from OpenVid~\cite{nan2024openvid}, 43.0K from DL3DV~\cite{ling2024dl3dv}, 30.3K from SpatialVID~\cite{wang2025spatialvid}, and 29.3K rendered along exploratory camera paths in Unreal Engine~5.
DL3DV and the rendered scenes cover static environments with long camera paths, whereas OpenVid and SpatialVID contribute dynamic content such as people, animals, and vehicles.
We also augment the single-view data with videos generated from text prompts by an open-source text-to-video model~\cite{minimax2026h3}.

\paragraph{SyncOpenVid: real-world synchronized videos.}
Recent video-to-video re-rendering models guided by explicit 4D~\cite{lin2026vista4d,minimax2026h3,cseti2026crossviewwarp} can reshoot a monocular video along a new camera path while keeping its dynamics, and we use them as a data engine for synchronized multi-view video (\cref{fig:data}a).
Given a source video from OpenVid~\cite{nan2024openvid}, we first reconstruct a dynamic point cloud from per-frame depth, camera poses, and masks of moving regions.
We then sample diverse camera paths that are collision-free, stay co-visible with the source, and move at bounded speed.
Each path is rendered from the point cloud into a geometric guide, from which the re-rendering model synthesizes the new view on the source timeline.
Each generated view inherits the events of the source, so the source and its generated views form one synchronized group with known cameras.
After filtering, SyncOpenVid contains about 60K groups of 5 to 20 seconds with 4.1 views on average, each consisting of a source video and one to four re-rendered views whose paths start either from the source camera or from a different pose.
Each re-rendered view is synchronized with its source, and re-rendered views of the same source agree on content visible in the source, but content that the source does not observe is generated independently for each view and need not be consistent across them.
SyncOpenVid is therefore hard to use directly for training a model over more than two views, and training always pairs a re-rendered view with its own source.

\paragraph{SyncInfinigen: simulated synchronized videos.}
Generated views inherit the geometric errors of the re-rendering model and rarely move far from the source camera.
To complement them with exact geometry and large viewpoint differences, we render indoor and outdoor scenes from Infinigen~\cite{raistrick2023infinigen}, populated with motion-captured humans and observed by four independently moving cameras on a shared timeline (\cref{fig:data}b).
The camera paths orbit, explore, and revisit the scene, so content seen by one camera is later observed again by the same or another camera, supervising synchronization and long-range consistency.
We retain about 10K groups (10 or 20~s, 3.7 views on average, \cref{fig:data}c).

\paragraph{Other simulated data.}
We also use 13.6K synchronized groups from MultiCamVideo~\cite{bai2025recammaster}, each with ten synchronized 5-second views rendered in Unreal Engine.

\begin{wrapfigure}{r}{0.46\textwidth}
\vspace{-1em}
\centering
\includegraphics[width=\linewidth]{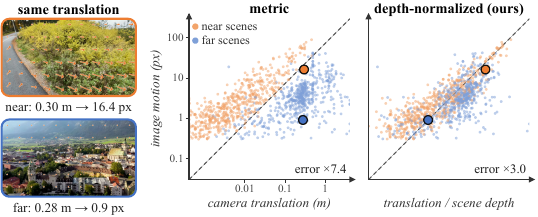}
\vspace{-1.2em}
\caption{\textbf{Depth-normalized camera translation.}
Left: nearly the same metric translation in a near and a far scene.
Right: image motion against metric and depth-normalized translation on near and far training scenes; outlined points are the two examples on the left.}
\label{fig:camnorm}
\vspace{-1em}
\end{wrapfigure}
\paragraph{Depth-normalized camera translation.}
Video world models are typically trained on mixed datasets whose camera translations are inconsistent in scale.
A common remedy is to rescale all cameras to metric units~\cite{zhang2026echowm,zhu2026sanawm,huang2026solarwm}.
The same metric motion, however, can produce very different image motion: almost the same 0.3-meter step moves the image by 16 pixels in a close-up scene but by less than one pixel in an aerial shot (\cref{fig:camnorm}, left), which makes precise camera control harder to learn.
Motivated by the fact that image motion is proportional to $\mathbf{t}/z$, we propose to further normalize the metric translation $\mathbf{t}$ by scene depth $z$.
After bringing all cameras to a unified metric scale, we estimate the inverse metric depth $q$ of the first frame as the geometric mean of two monocular estimates~\cite{wang2025moge2,piccinelli2025unidepthv2}, each a 10\%-trimmed mean of the per-pixel inverse depth, and use $\tilde{\mathbf{t}}=g\,q\,\mathbf{t}$, with $g$ one global gain shared by all datasets and the norm capped at $C$.
All views of a synchronized group share the reference view's $q$.
Because $q$ is an inverse depth, $\tilde{\mathbf{t}}$ is dimensionless and measures translation in units of the first frame's depth.
Camera trajectories can therefore be given directly in this unit at inference, without estimating $q$ or tuning the motion scale for each scene; $q$ is needed only to convert a given metric trajectory, and it is computed from the first frame alone.
We directly validate this choice on our training data, sampling near and far scenes from each source: image motion scatters against metric translation but concentrates against $\tilde{\mathbf{t}}$, and the error of predicting image motion drops from ${\times}7.4$ to ${\times}3.0$ (\cref{fig:camnorm}, right).
This indicates that the depth-normalized translation is a more consistent control signal across scenes than metric translation.

\paragraph{Training mixture.}
All clips are resized to $368{\times}640$ at 16~FPS and cut into buckets of 5, 7.5, 10, 15, and 20 seconds, and time-reversed copies of the clips are added as augmentation.
Cameras come from rendering for simulated scenes, from dataset annotations for DL3DV and SpatialVID, and from VGGT-based estimates for OpenVid, and all are converted to one metric convention before the normalization above.
Re-rendered views are filtered for how well they follow the commanded camera, warping artifacts, corrupted frames, temporal jitter, and a VLM quality score.
Each group carries one caption shared by all its views.
To support both single-player and multiplayer exploration, we mix single-view clips (with or without camera control) with synchronized multi-view groups at every training stage.

\section{Experiments}
\label{sec:experiment}

We evaluate \ours\ as a single model across observation settings.
After the implementation and the evaluation protocol (\cref{sec:implementation_details}), we compare it with prior methods in the multiplayer, source-video-based, and single-player settings (\cref{sec:comparison}), show further tasks served by the same weights (\cref{sec:showcase}), analyze the view-time formulation (\cref{sec:analysis}), and ablate and analyze the other designs (\cref{sec:ablation}).
The same weights serve all settings, which differ only in the given views and the generation order.

\subsection{Implementation Details}
\label{sec:implementation_details}

\paragraph{Model and training.}
\ours\ is built on Wan2.1-1.3B~\cite{wan2025wan} and generates every view at $368{\times}640$ and 16~FPS, with chunks of four latent frames (one second), four denoising steps per chunk, and a selection budget of $K{=}24$ frames.
With four views, the shared memory grows by 16 latent frames of 920 tokens per second and reaches about 300K tokens after 20 seconds.
Before Stage~1, we turn the text-to-video backbone into a 20-second image-to-video model and train the camera adapters, both on single-view videos.
Stage~1 then fine-tunes the full model for about 20K steps at a learning rate of $1{\times}10^{-5}$ and a global batch of 64.
Stage~2 trains for 8K steps at a learning rate of $2.5{\times}10^{-5}$ and a global batch of 128.
In Stage~3, the selectors are first trained with the KL objective for 600 steps with the generator frozen, and the generator is then trained with sparse attention jointly with the selectors for 1K steps.
Stage~4 optimizes the student and the critic at learning rates $2{\times}10^{-6}$ and $4{\times}10^{-7}$, with a global batch of 64 rollouts and a guidance scale of 3 for the teacher, for 2K steps with self-gradient forcing~\cite{zhuang2026selfgradient}.
All stages are optimized with AdamW, and training uses BF16 mixed precision, hybrid sharded data parallelism (HSDP), activation checkpointing, and FlashAttention-4, with gradient accumulation to keep the global batch fixed.
Unless stated otherwise, models in the analysis and ablations are distilled with Self Forcing~\cite{huang2025selfforcing} for 1K steps at a global batch of 32.

\paragraph{Evaluation protocol.}
We score every setting on four aspects.
\emph{Quality} is the MUSIQ~\cite{ke2021musiq} imaging quality of each view, as in WorldMemBench~\cite{wmb2026}, reported to confirm that consistency does not come from blurry or static output.
\emph{Synchronization} (Sync) follows PlenopticDreamer~\cite{fu2026plenoptic}, counting the pixels that RoMa~\cite{edstedt2024roma} matches with high confidence between views at the same time; we keep only matches consistent with the commanded relative camera, with an epipolar (Sampson) error below 8 pixels, or a homography for pure rotation, so a view that does not move as commanded gains nothing, and with a source video we match each generated frame to the source frame at the same time.
\emph{Memory} is the PSNR / LPIPS between frames at the same pose before and after the view leaves it, on static scenes.
With several views, we also count such geometry-checked matches between frames at least two seconds apart that look at the same region, within the same view (Same) or across views (Cross).
\emph{Camera control} is the rotation and translation RPE of the camera path estimated by Depth Anything~3~\cite{lin2025da3} and ViPE~\cite{huang2025vipe}, after aligning it to the commanded path, as in WorldMemBench.
For the analysis and ablation models distilled with Self Forcing, multiplayer evaluation uses 50 in-domain and 50 open-domain image groups instead of the 124 groups of the main comparison.

\subsection{Comparison with Prior Methods}
\label{sec:comparison}

We compare \ours\ with the strongest available methods in each of the three observation settings: several players exploring one world together (\cref{sec:multiplayer}), new views generated around a given video (\cref{sec:videobased}), and a single player with memory (\cref{sec:singleplayer}).
In each setting we measure synchronization across views, memory at revisited poses, camera following, and image quality.

\subsubsection{Multiplayer Exploration}
\label{sec:multiplayer}

\paragraph{Evaluation set.}
We build multiplayer camera trajectories from basic actions (pan, tilt, translation, dolly, orbit, and their combinations) such that the views of a group pass through shared poses and every view leaves poses and returns to them, which allows memory to be measured exactly.
We use 124 groups of 20 seconds, each starting from an open-domain image and generated with two, three, and four views.

\paragraph{Baselines.}
ConsistWorld~\cite{xu2026consistworld} is the closest released multiplayer world model with camera control: it streams several views of static synthetic scenes and retrieves one past chunk per view by frustum overlap.
Other multiplayer models are action-conditioned within one game or simulator~\cite{savva2026solaris,liu2026gammaworld,wu2026multiworld} and cannot follow free camera paths in open-domain scenes.
We therefore re-implement their architectures and their distillation with Self Forcing~\cite{huang2025selfforcing} on our backbone, with the same data and full history: Solaris~\cite{savva2026solaris}, which advances all views in lockstep and denoises them jointly, and $\gamma$-World~\cite{liu2026gammaworld}, which additionally exchanges information across views through a few compressed hub tokens.

\begin{table}[!t]
\centering
\small
\setlength{\tabcolsep}{3.2pt}
\begin{tabular}{lcccccccc}
\toprule
& & & \multicolumn{4}{c}{Memory} & \multicolumn{2}{c}{Camera RPE$\downarrow$} \\
\cmidrule(lr){4-7}\cmidrule(lr){8-9}
Method & Quality$\uparrow$ & Sync$\uparrow$ & PSNR$\uparrow$ & LPIPS$\downarrow$ & Same$\uparrow$ & Cross$\uparrow$ & Rot. & Trans. \\
\midrule
ConsistWorld~\cite{xu2026consistworld}$^\dagger$ & 0.535 & 30.7 & 17.80 & 0.235 & 39.3 & 31.2 & 0.574 & 1.839 \\
Solaris$^*$~\cite{savva2026solaris} & 0.668 & 44.1 & 16.12 & 0.277 & 50.8 & 40.7 & \textbf{0.353} & 0.714 \\
$\gamma$-World$^*$~\cite{liu2026gammaworld} & 0.675 & 23.5 & 16.44 & 0.271 & 51.8 & 24.5 & 0.363 & \textbf{0.670} \\
\ours & \textbf{0.678} & \textbf{45.3} & \textbf{19.07} & \textbf{0.168} & \textbf{63.2} & \textbf{50.4} & 0.363 & 0.686 \\
\bottomrule
\end{tabular}
\vspace{-0.5em}
\caption{\textbf{Two-player exploration.} Sync: geometry-checked RoMa matched pixels ($\times10^3$) between the two views at the same time. Memory: PSNR / LPIPS of same-pose revisits, between frames at the same pose before and after the view leaves it, and matched pixels ($\times10^3$) between frames at least two seconds apart that look at the same region, within the same view (Same) or across views (Cross). $^*$Architecture and distillation method re-implemented on our backbone and data. $^\dagger$Generated at $416{\times}240$ and upsampled for scoring.}
\label{tab:mp2}
\end{table}

\begin{table}[!t]
\centering
\small
\setlength{\tabcolsep}{2.4pt}
\begin{tabular}{lccccccccc}
\toprule
& \multicolumn{3}{c}{Sync$\uparrow$} & \multicolumn{3}{c}{Memory PSNR$\uparrow$ / LPIPS$\downarrow$} & \multicolumn{3}{c}{Cross-view memory$\uparrow$} \\
\cmidrule(lr){2-4}\cmidrule(lr){5-7}\cmidrule(lr){8-10}
Method & $N{=}2$ & $N{=}3$ & $N{=}4$ & $N{=}2$ & $N{=}3$ & $N{=}4$ & $N{=}2$ & $N{=}3$ & $N{=}4$ \\
\midrule
ConsistWorld~\cite{xu2026consistworld}$^\dagger$ & 30.7 & 29.2 & 27.6 & 17.80/.235 & 17.29/.255 & 16.74/.277 & 31.2 & 28.7 & 26.2 \\
\ours & \textbf{45.3} & \textbf{45.8} & \textbf{44.8} & \textbf{19.07}/\textbf{.168} & \textbf{18.54}/\textbf{.192} & \textbf{18.30}/\textbf{.195} & \textbf{50.4} & \textbf{49.1} & \textbf{49.2} \\
\bottomrule
\end{tabular}
\vspace{-0.5em}
\caption{\textbf{Scaling the number of players.} The same groups are generated with two, three, and four views by ConsistWorld and \ours. Sync and cross-view memory: geometry-checked RoMa matched pixels ($\times10^3$), averaged over all pairs of views; memory is averaged over views. $^\dagger$Generated at $416{\times}240$ and upsampled for scoring.}
\label{tab:mpscale}
\vspace{-1em}
\end{table}

\paragraph{Results.}
As shown in \cref{tab:mp2}, \ours\ leads in synchronization, in memory within and across players, and in image quality.
\ours, Solaris, and $\gamma$-World follow the commanded cameras with comparable accuracy, which we attribute to their shared backbone, camera conditioning module, and training data.
Solaris synchronizes the two players nearly as well as \ours\ but falls behind in memory.
We hypothesize that lockstep denoising drives the model toward agreement between views at the same time step while paying less attention to consistency with the history.
$\gamma$-World is comparable to Solaris in the memory of each player, on PSNR, LPIPS, and same-view memory, but it is the weakest on every cross-view measure, in both synchronization and cross-view memory, suggesting that a few compressed hub tokens cannot carry enough information to keep the players consistent.
ConsistWorld is reasonable in same-pose revisits but has the fewest matched pixels between frames of the same view that see the same region from different viewpoints, so its scene does not stay consistent once the viewpoint changes.
It also degrades further with three and four players, while \ours\ keeps synchronization and memory nearly constant from two to four players (\cref{tab:mpscale}).

\begin{figure*}[!t]
\centering
\includegraphics[width=\linewidth]{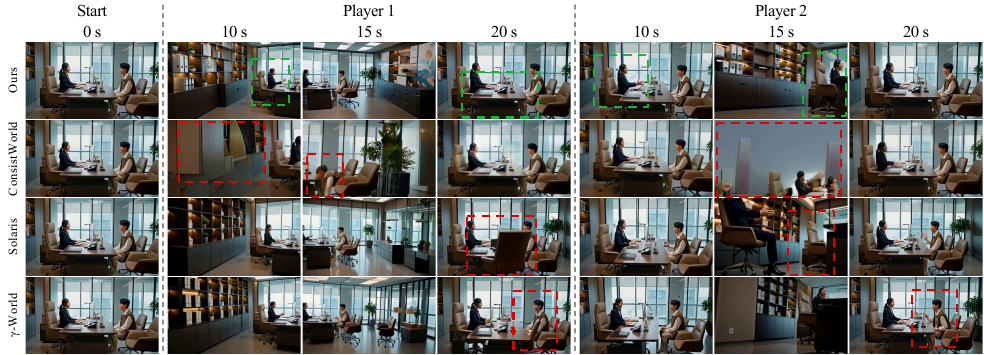}
\vspace{-1.2em}
\caption{\textbf{Qualitative two-player comparison.} All methods start from the same image. Green boxes mark regions that \ours\ keeps consistent across time and players; red boxes mark inconsistencies of the baselines.}
\label{fig:qual_mp}
\vspace{-1em}
\end{figure*}

We show these failures qualitatively in \cref{fig:qual_mp}, marking errors of the baselines with red boxes.
Solaris adds a chair that was not there when player~1 revisits the start at 20 seconds, and at 15 seconds the woman is no longer in her chair in the view of player~2, so both frames are inconsistent with the start frame.
$\gamma$-World breaks synchronization at 20 seconds, where the man raises his hand in one player's view but not in the other's.
ConsistWorld degrades strongly in quality at 10 and 15 seconds.
\ours\ stays sharp, synchronized, and consistent with the start frame at all three times (green boxes).

\subsubsection{Source-Video-Based Exploration}
\label{sec:videobased}

\paragraph{Evaluation sets.}
We collect 100 cases by pairing open-domain source videos lasting 10--20 seconds with diverse camera trajectories.
At inference, each source video is cached as one view before generation, with its camera poses estimated in the same way as for the training data.
Each new view follows a trajectory that leaves a region and returns to it. We measure memory when the view revisits a newly generated region and evaluate synchronization with the source throughout the clip.
We also evaluate sequential reshooting~\cite{fu2026plenoptic}, in which each source video is reshot three times, with each take conditioned on the source and all earlier takes.
We collect 100 five-second cases in which the three takes follow different trajectories that pass through a common camera pose, where we measure consistency across takes.

\paragraph{Baselines.}
For source-video-based exploration, we compare with InSpatio-World 1.0 and 1.5~\cite{team2026inspatio}.
Both versions use point-cloud guidance and a sliding window of recent frames to re-render the source video along a new camera trajectory.
For sequential reshooting, we reimplement PlenopticDreamer~\cite{fu2026plenoptic} because its model weights were not released.
We follow the published method and train on MultiCamVideo~\cite{bai2025recammaster}, as in the original work, using our 1.3B backbone.

\begin{table*}[!t]
\centering
\footnotesize
\setlength{\tabcolsep}{3pt}
\begin{minipage}[t]{0.485\linewidth}
\centering
\textbf{(a)} Source-video-based exploration\\[2pt]
\scalebox{0.82}{%
\begin{tabular}{lcccccc}
\toprule
& & & \multicolumn{2}{c}{Memory} & \multicolumn{2}{c}{Camera RPE$\downarrow$} \\
\cmidrule(lr){4-5}\cmidrule(lr){6-7}
Method & Quality$\uparrow$ & Sync$\uparrow$ & PSNR$\uparrow$ & LPIPS$\downarrow$ & Rot. & Trans. \\
\midrule
InSpatio-World 1.0~\cite{team2026inspatio} & 0.498 & 21.8 & 18.99 & 0.337 & 0.901 & 1.397 \\
InSpatio-World 1.5~\cite{team2026inspatio} & \textbf{0.531} & 25.9 & 21.36 & 0.255 & 0.788 & 1.213 \\
\ours & 0.521 & \textbf{28.9} & \textbf{22.04} & \textbf{0.180} & \textbf{0.595} & \textbf{1.153} \\
\bottomrule
\end{tabular}}
\end{minipage}\hfill
\begin{minipage}[t]{0.495\linewidth}
\centering
\textbf{(b)} Sequential reshooting, three takes\\[2pt]
\scalebox{0.82}{%
\begin{tabular}{lccccccc}
\toprule
& & \multicolumn{2}{c}{Sync$\uparrow$} & \multicolumn{2}{c}{Memory} & \multicolumn{2}{c}{Camera RPE$\downarrow$} \\
\cmidrule(lr){3-4}\cmidrule(lr){5-6}\cmidrule(lr){7-8}
Method & Quality$\uparrow$ & Source & Takes & PSNR$\uparrow$ & LPIPS$\downarrow$ & Rot. & Trans. \\
\midrule
PlenopticDreamer$^*$~\cite{fu2026plenoptic} & \textbf{0.523} & 26.0 & 31.1 & 20.30 & 0.258 & 0.460 & 2.160 \\
\ours & 0.519 & \textbf{35.9} & \textbf{59.2} & \textbf{34.00} & \textbf{0.029} & \textbf{0.433} & \textbf{1.358} \\
\bottomrule
\end{tabular}}
\end{minipage}
\vspace{-0.3em}
\caption{\textbf{Source-video-based exploration.} (a)~Sync: geometry-checked RoMa matched pixels ($\times10^3$) to the source video at the same time; memory at revisited poses. (b)~Sync of each take to the source (Source) and between takes (Takes), averaged; memory against the earlier take at the same pose. $^*$Reimplemented with our 1.3B backbone and trained on MultiCamVideo as in its original setting, since its weights are not released.}
\label{tab:v2v}
\end{table*}

\begin{figure*}[!t]
\centering
\includegraphics[width=\linewidth]{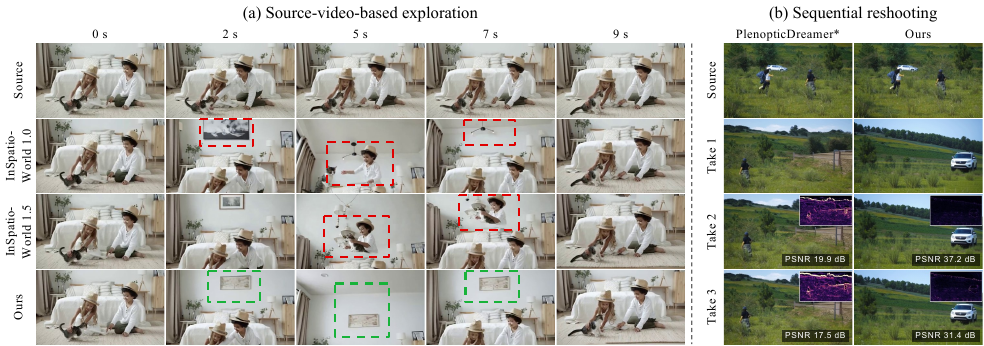}
\vspace{-1.2em}
\caption{\textbf{Qualitative comparison for source-video-based exploration.} (a)~A new view that tilts up and back down from the source camera; red boxes mark inconsistent regions of InSpatio-World, green boxes the same regions generated by \ours. (b)~Three takes of a sequential reshoot at a time step where all takes share the same pose, with PSNR against the first take. Insets show absolute differences from the first take (brighter means larger).}
\label{fig:qual_v2v}
\vspace{-1em}
\end{figure*}

\paragraph{Results.}
As shown in \cref{tab:v2v}a, \ours\ is the most synchronized with the source video and keeps revisited regions far more consistent than both versions of InSpatio-World, at comparable image quality.
InSpatio-World 1.5 improves on 1.0 in every measure but stays below \ours, and both retain little of the regions generated outside the source view.
\Cref{fig:qual_v2v}(a) shows a new camera tilting up from the source view and back down.
As InSpatio-World 1.0 tilts up, a picture appears on the wall, the child then appears in the upper part of the frame, and when the camera tilts back down the picture is gone; InSpatio-World 1.5 shows a similar inconsistency and keeps the artifact in later frames (red boxes).
\ours\ stays synchronized with the source and renders the region above the scene the same way each time the camera looks at it (green boxes), showing strong memory consistency.

In sequential reshooting (\cref{tab:v2v}b), \ours\ is more accurate than PlenopticDreamer~\cite{fu2026plenoptic} on every measure except image quality.
\Cref{fig:qual_v2v}(b) shows that the takes of PlenopticDreamer look consistent with each other but differ in framing and detail when all three reach the same pose, with a PSNR of 17--20~dB against the first take, whereas \ours\ reproduces the first take closely, at 31--37~dB.

\begin{table*}[p]
\centering
\small
\setlength{\tabcolsep}{3.3pt}
\resizebox{\textwidth}{!}{%
\begin{tabular}{lc|cc|ccccccc|c|cc}
\toprule
& & \multicolumn{2}{c|}{Quality$\uparrow$} & \multicolumn{7}{c|}{Static memory$\uparrow$} & Dynamic$\uparrow$ & \multicolumn{2}{c}{Camera RPE$\downarrow$} \\
Model & Params & Imaging & Aesth. & Hum.\ ID & Hum.\ App. & Obj.\ App. & Obj.\ Geo. & Env.\ Vis. & Env.\ Depth & Env.\ Rec. & memory & Rot. & Trans. \\
\midrule
HY-WorldPlay~\cite{sun2025worldplay} & 8.3B & 0.627 & 0.513 & \textbf{0.828} & \textbf{0.830} & \underline{0.879} & \underline{0.761} & \underline{0.947} & \underline{0.905} & \underline{0.619} & 0.294 & \underline{0.417} & 0.609 \\
Matrix-Game 3~\cite{matrixgame3} & 5B & 0.657 & 0.508 & 0.483 & 0.502 & 0.612 & 0.518 & 0.782 & 0.611 & 0.423 & 0.046 & 0.554 & \textbf{0.424} \\
Matrix-Game 3.5~\cite{matrixgame35} & 5B & 0.564 & 0.420 & 0.019 & 0.043 & 0.471 & 0.457 & 0.620 & 0.645 & 0.390 & 0.240 & 0.837 & 1.018 \\
SANA-WM~\cite{zhu2026sanawm} & 2.6B & 0.502 & 0.426 & 0.134 & 0.251 & 0.328 & 0.314 & 0.537 & 0.668 & 0.367 & 0.415 & 0.464 & 0.771 \\
YUME~\cite{yume} & 5B & \textbf{0.683} & \underline{0.532} & 0.298 & 0.551 & 0.531 & 0.449 & 0.682 & 0.676 & 0.347 & \underline{0.775} & 0.529 & 0.853 \\
LingBot-World~\cite{lingbotworld} & 14B & 0.624 & 0.525 & 0.393 & 0.661 & 0.448 & 0.418 & 0.728 & 0.680 & 0.364 & \textbf{0.808} & 0.637 & 0.575 \\
LingBot-World v2~\cite{lingbotworld2} & 14B & 0.654 & 0.519 & 0.534 & 0.645 & 0.564 & 0.506 & 0.694 & 0.517 & 0.253 & 0.696 & 0.439 & 0.565 \\
Evoke~\cite{evoke2026} & 14B & \underline{0.668} & 0.520 & 0.550 & 0.762 & 0.710 & 0.651 & 0.762 & 0.730 & 0.400 & 0.706 & 0.573 & 0.838 \\
DreamX-World~\cite{dreamx2026world} & 5B & 0.657 & \textbf{0.533} & 0.286 & 0.556 & 0.569 & 0.491 & 0.610 & 0.419 & 0.105 & 0.563 & 0.928 & 1.139 \\
\midrule
\ours & 1.3B & 0.660 & 0.523 & \underline{0.671} & \underline{0.779} & \textbf{0.882} & \textbf{0.823} & \textbf{0.957} & \textbf{0.944} & \textbf{0.655} & 0.578 & \textbf{0.224} & \underline{0.472} \\
\bottomrule
\end{tabular}}
\vspace{-0.5em}
\caption{\textbf{Single-player exploration on WorldMemBench.} Memory and camera numbers of the baselines are taken from the official leaderboard; quality is computed by us on the released videos of all models, resized to $640{\times}368$, the resolution of \ours. Params: the deployed real-time causal model. Best in bold, second underlined.}
\label{tab:wmb}
\vspace{-1em}
\end{table*}

\begin{table*}[!t]
\centering
\footnotesize
\setlength{\tabcolsep}{6pt}
\begin{tabular}{l|cc|cc|cc|cc}
\toprule
& \multicolumn{2}{c|}{Overall} & \multicolumn{2}{c|}{0--120$^\circ$} & \multicolumn{2}{c|}{120--240$^\circ$} & \multicolumn{2}{c}{240--360$^\circ$} \\
Method & PSNR$\uparrow$ & LPIPS$\downarrow$ & PSNR$\uparrow$ & LPIPS$\downarrow$ & PSNR$\uparrow$ & LPIPS$\downarrow$ & PSNR$\uparrow$ & LPIPS$\downarrow$ \\
\midrule
LingBot-World v2~\cite{lingbotworld2} & 9.76 & 0.669 & 9.79 & 0.677 & 9.69 & 0.668 & 9.79 & 0.663 \\
HY-WorldPlay~\cite{sun2025worldplay} & 12.23 & 0.572 & 11.57 & 0.624 & \underline{12.13} & 0.563 & 12.97 & 0.527 \\
LOCI~\cite{loci} & \underline{13.39} & \underline{0.454} & \underline{14.07} & \underline{0.404} & 11.99 & \underline{0.549} & \underline{13.97} & \underline{0.420} \\
\ours & \textbf{16.32} & \textbf{0.303} & \textbf{18.25} & \textbf{0.185} & \textbf{14.24} & \textbf{0.443} & \textbf{16.24} & \textbf{0.297} \\
\bottomrule
\end{tabular}
\caption{\textbf{Two full rotations.} Each frame of the second lap is compared with the frame of the first lap at the same pose; we report the overall score and the score in each third of the turn. Best in bold, second underlined.}
\label{tab:spin}
\vspace{-1em}
\end{table*}

\begin{figure*}[p]
\centering
\includegraphics[width=0.9425\textwidth]{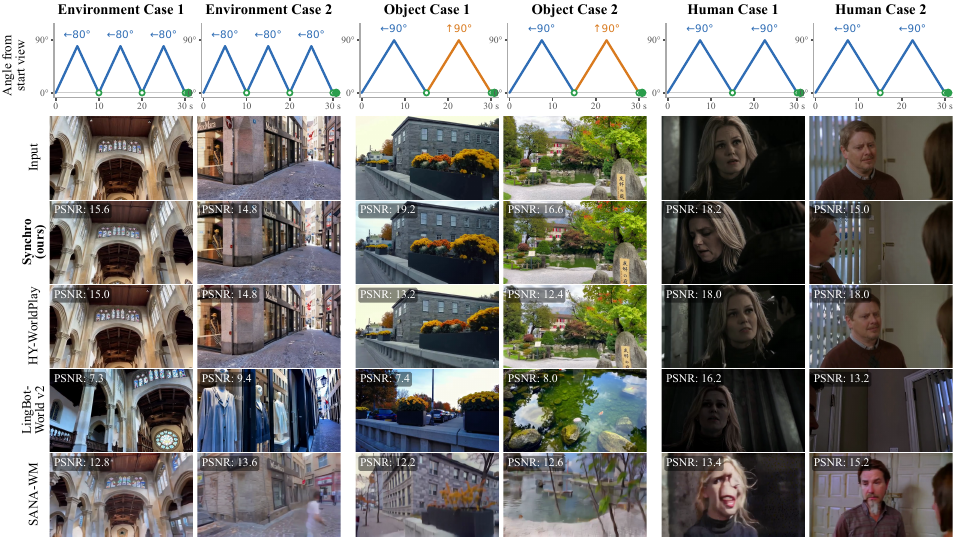}\\[-0.2em]
{\small (a) WorldMemBench}\\[0.4em]
\includegraphics[width=\textwidth]{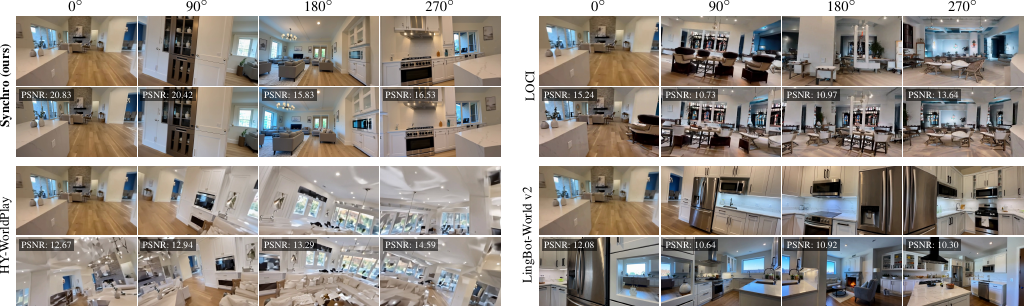}\\[-0.1em]
{\small (b) Two full rotations}
\caption{\textbf{Qualitative single-player comparison.} (a) WorldMemBench static-memory cases. Top: the official camera motion of each case, plotted as the angle between the current and the starting view over time; each turn is labeled with its direction (blue: left or right, orange: up), and circles mark the returns to the starting view. Below: the input frame and the last frame of each model, with its PSNR against the input frame. (b) Two full rotations. For each method, the first row shows the first lap and the second row shows the second lap at the same camera angles, with each second-lap frame's PSNR against the first-lap frame at the same pose.}
\label{fig:sp_qual}
\end{figure*}

\subsubsection{Single-Player Exploration}
\label{sec:singleplayer}

\paragraph{Evaluation sets.}
Although \ours\ is trained mainly on synchronized multi-view videos, single-player exploration is the case $N{=}1$ of the same model, and we evaluate it on WorldMemBench~\cite{wmb2026}, which measures memory of humans, objects, and environments when the camera revisits them, the persistence of dynamic events, and camera following.
As a stringent test of memory, we further build a full-rotation benchmark of 30 scenes, in which the camera turns 360 degrees twice, so that during the second lap every frame has been generated once before at the same pose; we compare each second-lap frame with the first-lap frame at the same pose.

\paragraph{Baselines.}
On WorldMemBench, we compare with the nine world models on its leaderboard, using the reported memory and camera numbers and computing image quality ourselves on their released videos at our resolution; on full rotations, we compare with LOCI~\cite{loci}, HY-WorldPlay~\cite{sun2025worldplay}, and LingBot-World v2~\cite{lingbotworld2}.

\paragraph{Results.}
Although trained mainly on multi-view data, \ours\ also shows strong single-player exploration.
On WorldMemBench (\cref{tab:wmb} and \cref{fig:sp_qual}a), it ranks first or second on every static memory metric, ahead of many 5B and 14B models that keep humans, objects, and environments less consistent when the camera comes back to them.
For dynamic memory, which asks an event to continue plausibly while it is out of view, \ours\ sits in the middle of the ranking, and its imaging and aesthetic scores stay close to those of the other models.
Its camera control is also the most accurate overall, reducing the rotation error from 0.417 for the next best model, HY-WorldPlay, to 0.224, about half, with the second lowest translation error.
Similarly, on full rotations (\cref{tab:spin} and \cref{fig:sp_qual}b), \ours\ outperforms all baselines in every third of the turn, with the largest margin in the first third.
In \cref{fig:sp_qual}a, the last frame of \ours\ returns to the input view in the environment and object cases, whereas LingBot-World v2 and SANA-WM often return to a different scene.
HY-WorldPlay also returns to the input view, but its person stays almost still, while ours keeps moving out of view, with the background and the person's appearance unchanged on return.
In \cref{fig:sp_qual}b, the second lap of \ours\ closely reproduces the first, whereas LOCI and HY-WorldPlay generate different content at the same poses and LingBot-World v2 already leaves the starting room in the first lap.

\subsection{Capability Showcase}
\label{sec:showcase}

Our view-time formulation unifies diverse generation tasks through the construction and use of a shared observation memory. Different applications are defined by what observations are cached and which view is generated next. Several of these capabilities, previously demonstrated with much larger models, emerge in our 1.3B-parameter model under a modest training budget. Below, we show the resulting capabilities and applications with the same model weights.

\begin{figure*}[p]
\centering
\includegraphics[width=\linewidth]{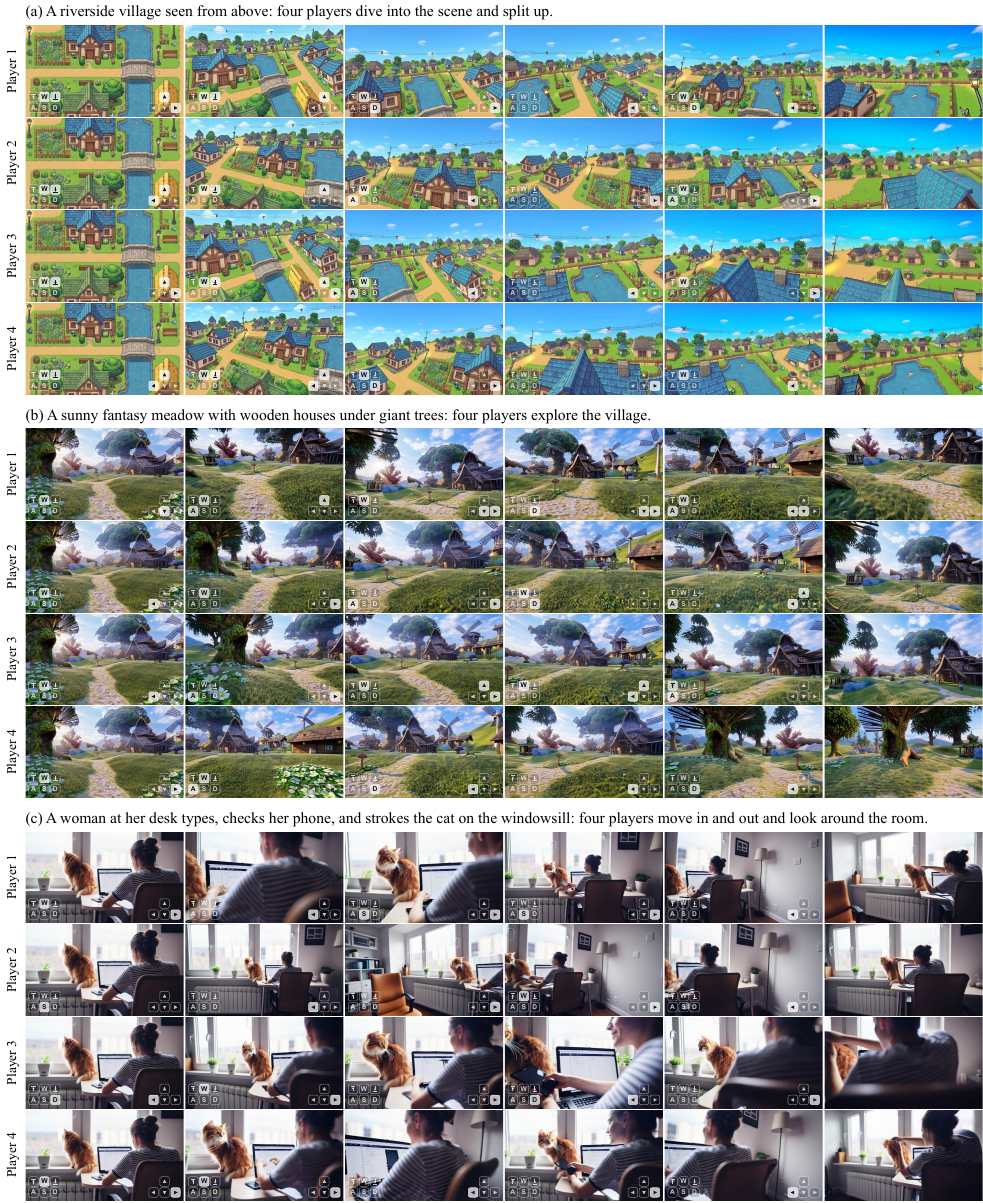}
\vspace{-1.2em}
\caption{\textbf{Multiplayer exploration from a single image.} Each example shows four players started from the same image. Each column shows the same time step in every view, and time runs from left to right. The keys drawn on a frame are those held until the next column: moving, rising and descending at the bottom left, looking at the bottom right.}
\label{fig:show_i2v}
\end{figure*}

\begin{figure*}[p]
\centering
\includegraphics[width=\linewidth]{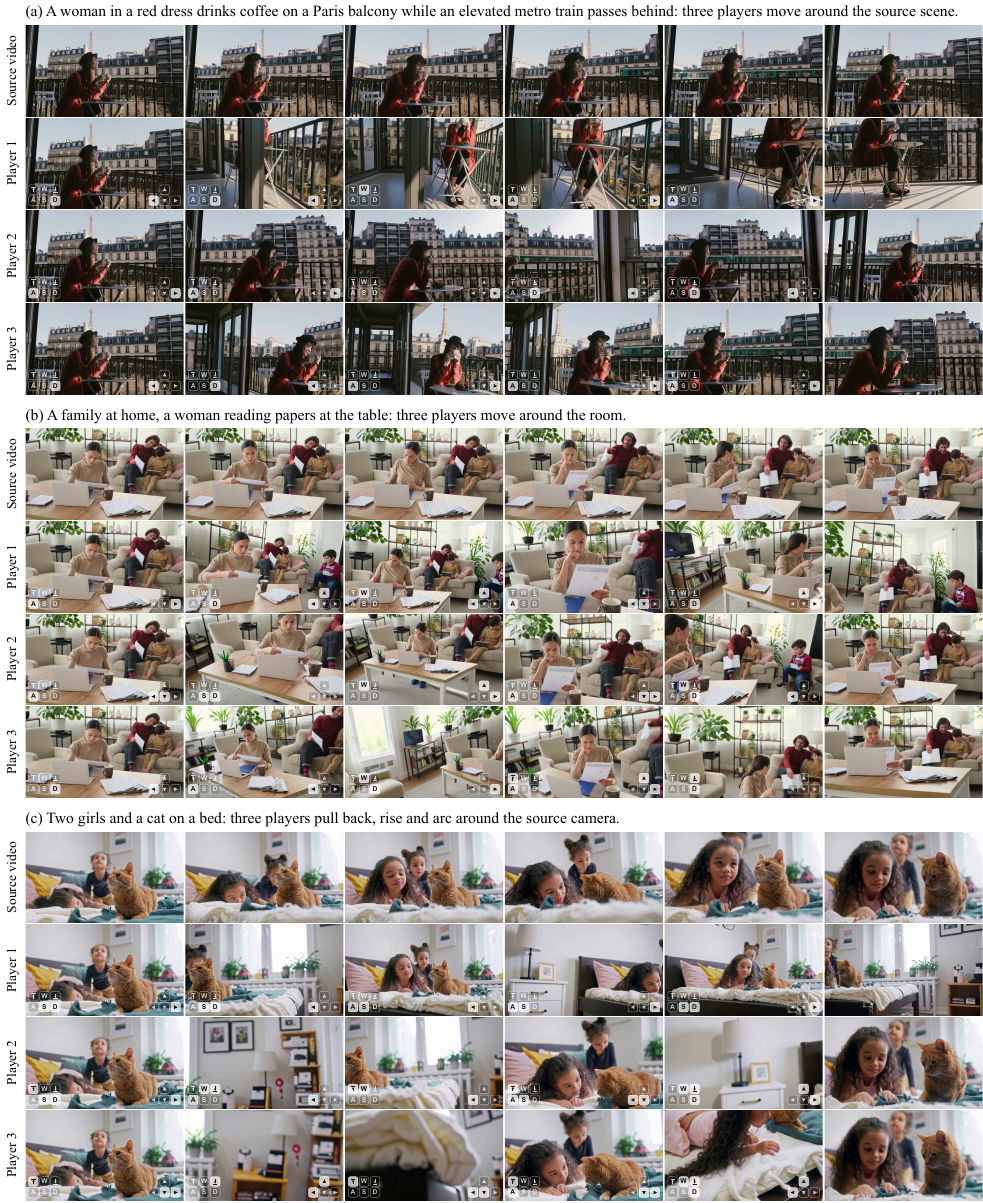}
\vspace{-1.2em}
\caption{\textbf{Source-video-based multiplayer exploration.} In each example the top row is the source video, which is cached before generation, and the other rows are three players exploring the same scene. Each column shows the same time step in every view, and time runs from left to right. The keys follow \cref{fig:show_i2v}.}
\label{fig:show_v2v}
\end{figure*}

\paragraph{Core capabilities.}
As demonstrated in \cref{sec:comparison}, \ours\ supports multiple players exploring a shared world from a single image or a source video. \cref{fig:show_i2v} and \cref{fig:show_v2v} provide additional visual examples of these two settings. Together with \cref{fig:teaser}, these examples span visual styles from real photographs and videos to game-like and animated scenes, and diverse subjects such as people, animals, and buildings. Across them, the players' views remain synchronized and consistent with each other, and worlds started from a single image still evolve with natural motion, such as people at work or a moving cat, instead of staying static.

\begin{figure*}[p]
\centering
\includegraphics[width=\linewidth]{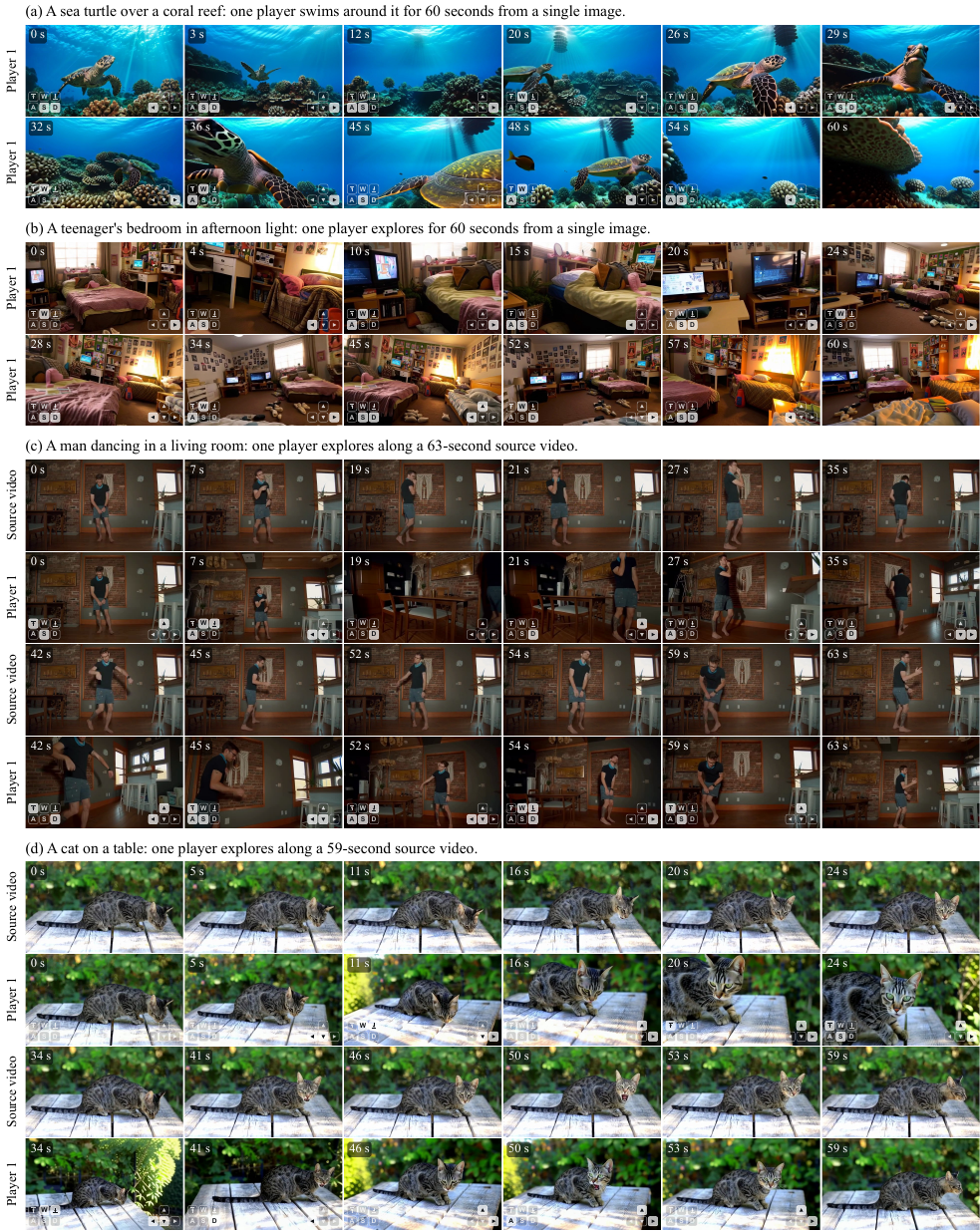}
\vspace{-1.2em}
\caption{\textbf{Length extrapolation.} 60-second rollouts, three times the length of the training clips. (a, b) Single-view exploration from a single image, with the keys held until the next frame. (c, d) A player exploring along a source video, shown below the source frame at the same time, with the keys of its camera offset.}
\label{fig:show_extrap}
\end{figure*}

\begin{figure*}[p]
\centering
\includegraphics[width=\linewidth]{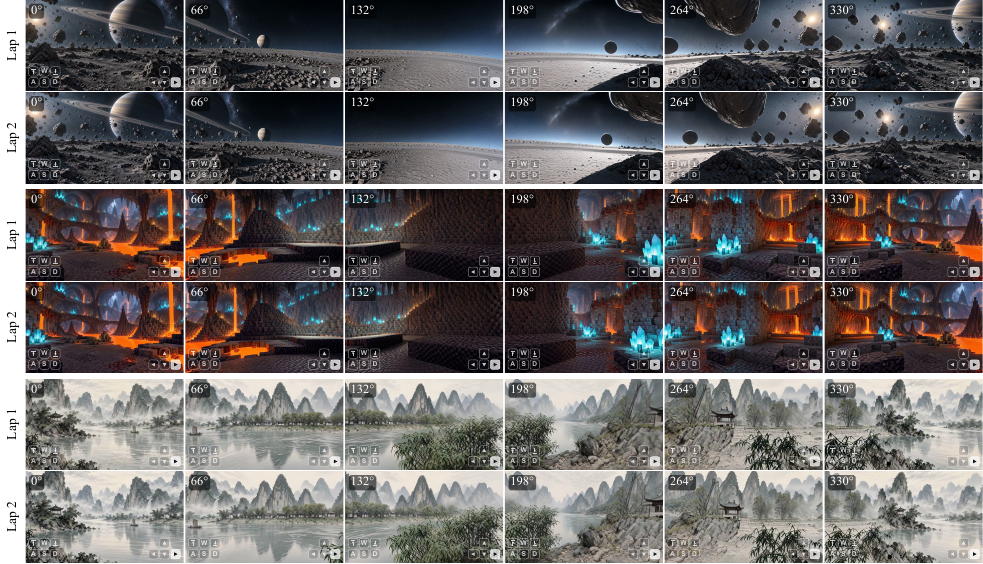}
\caption{\textbf{Length extrapolation: two full rotations.} Three 40-second, 720$^\circ$ rollouts, each shown as two rows: the first and second revolutions at matching headings from 0$^\circ$ to 330$^\circ$. Keys indicate rightward camera rotation.}
\label{fig:show_rotate720}
\vspace{.3em}
\includegraphics[width=\linewidth]{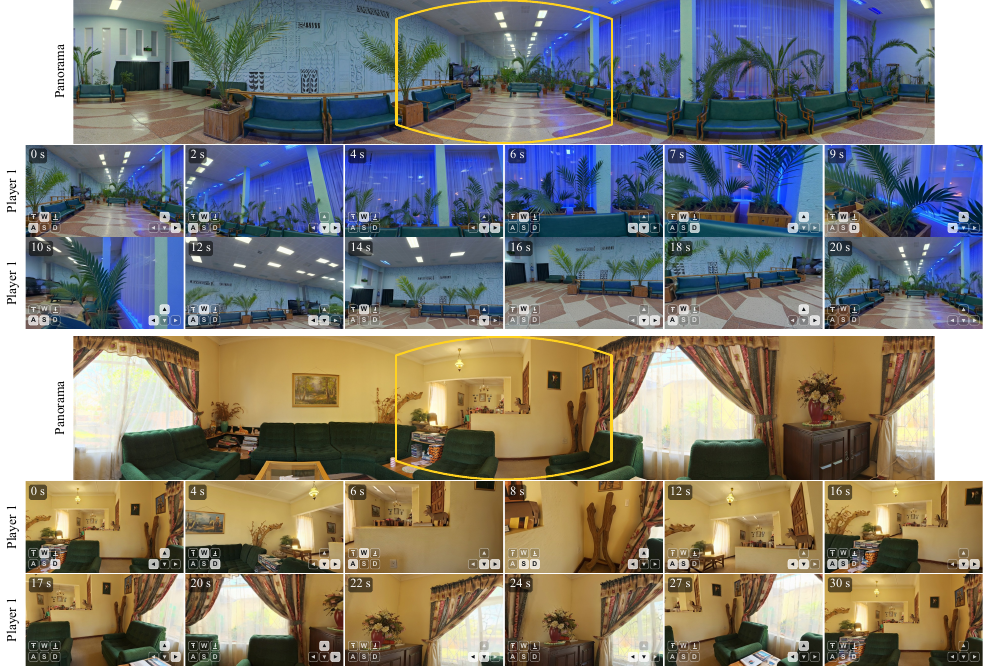}
\caption{\textbf{Panorama-based exploration.} Each panorama is aligned to the initial view (yellow outline) and shows its middle third in height, the part covered by the cached sweep. The player walks away while looking left and right and later returns, and the generated views stay consistent with the panorama. Keys indicate the controls held until the next frame.}
\label{fig:show_pano}
\end{figure*}

\begin{figure*}[p]
\centering
\includegraphics[width=\linewidth,height=.90\textheight,keepaspectratio]{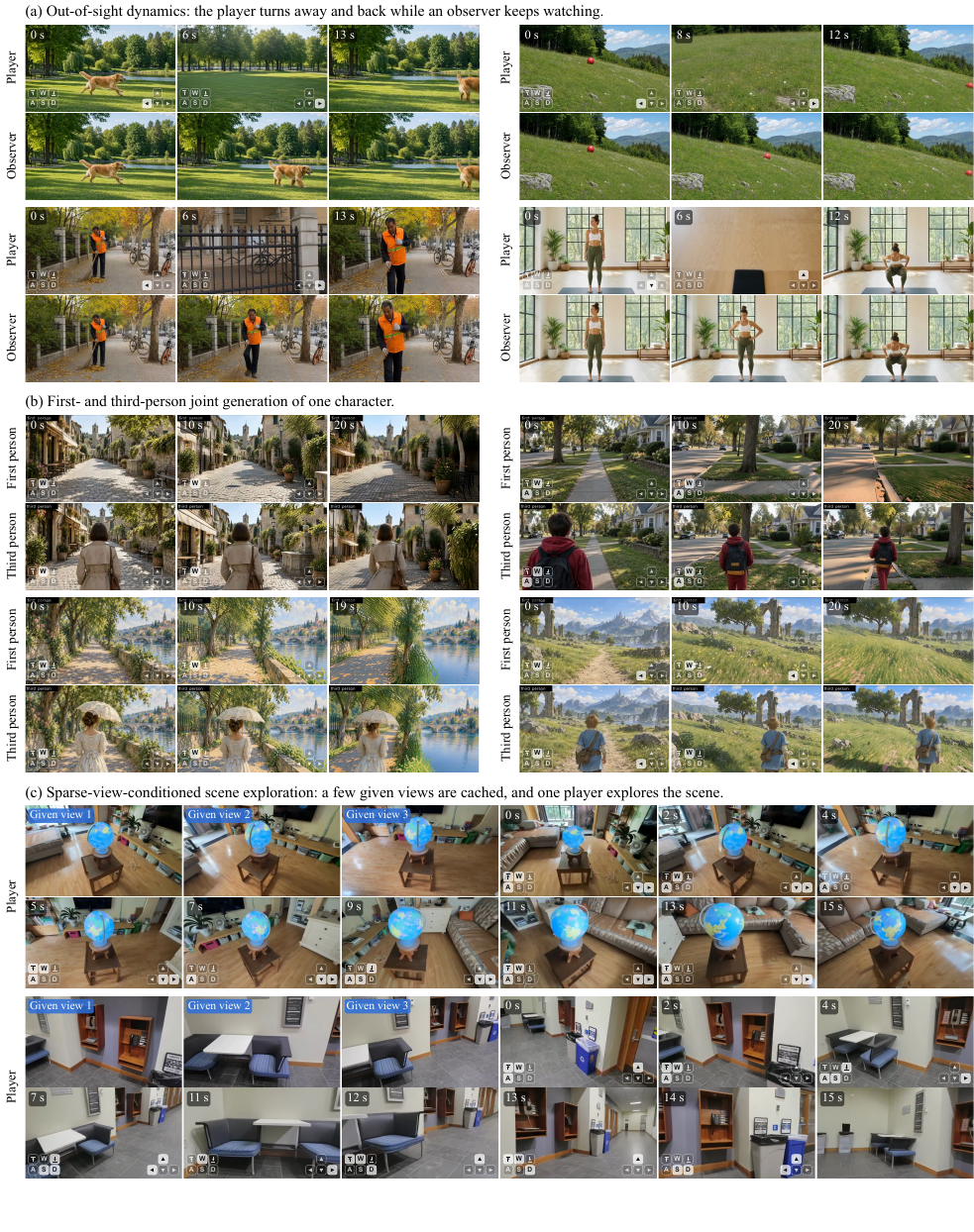}
\vspace{-2.5em}
\caption{\textbf{Applications of \ours.} (a) Out-of-sight dynamics: the player turns away and back while an observer keeps watching the event. (b) First- and third-person joint generation. (c) Sparse-view-conditioned scene exploration: three given views are cached, and the player's rollout starts to their right and continues on the second row. Each column shows the same time in every row, and the keys are those held until the next frame.}
\label{fig:showcase}
\end{figure*}

\paragraph{Length extrapolation.}
Although \ours\ is only trained on videos up to 20 seconds, it generalizes well to 60-second single-view rollouts from an image or a video (\cref{fig:show_extrap}) and 40-second full-rotation rollouts (\cref{fig:show_rotate720}), keeping revisited content consistent, an emergent ability that we analyze quantitatively in \cref{sec:analysis}.

\paragraph{Panorama-based exploration.} We render a sweep of the panorama as a video and cache it with its camera rotations as one view, so the players explore the scene consistently with the cached observations (\cref{fig:show_pano}).

\paragraph{Sparse-view-conditioned scene exploration.} Reconstructing and generating 3D scenes from sparse input views are capabilities in high demand. We cache the given views, with their camera poses, as the roots of the other view slots, and the player explores the scene through novel-view generation (\cref{fig:showcase}(c)).

\paragraph{First- and third-person joint generation.} Switching between first- and third-person perspectives is a common need for players and spectators in games. The two views start from different initial poses, one at the character and one behind it, and \ours\ generates them as synchronized views zero-shot (\cref{fig:showcase}(b)), without training on such paired gameplay data. Its prompt following lets the third-person view show the character motion described in the text.

\paragraph{Out-of-sight dynamics.} Maintaining event progression outside a player’s field of view is an essential challenge for interactive world models. Similar in spirit to LiveWorld~\cite{duan2026liveworld}, we use an auxiliary observer view to continuously model an event’s evolution and update the shared memory while the main player looks elsewhere. Unlike LiveWorld, the observer view is generated only in latent space and cached, without decoding it to pixels. Upon returning, the player sees the event’s evolved state, consistent with the observer’s ongoing observations (\cref{fig:showcase}(a)).

\subsection{Why View-Time Autoregression?}
\label{sec:analysis}

\paragraph{Core findings and hypothesis.} For a fair comparison, view-time, single-view, and lockstep autoregression share the backbone and training data and all use dense attention. Single-view autoregression rolls each view out alone, and lockstep autoregression advances and denoises all views jointly at each step.
\Cref{tab:inrange} compares the models within the 20-second training range.
The single-view model does not support synchronized multi-view generation.
With one view, lockstep AR shows memory comparable to single-view AR. View-time autoregression keeps revisited content the most consistent with a single view, 1.1~dB above single-view autoregression on the full rotation and 1.0~dB on revisits.
With two to four views, it leads in memory and cross-view memory at every number of views; its synchronization is comparable to that of lockstep autoregression with two views and higher from three views on, and its margins in synchronization and cross-view memory grow with the number of views, to 5.8K and 7.3K matched pixels with four views.
These results motivate our \textit{hypothesis} that view-time training encourages robust and flexible use of cached context, reducing reliance on biases tied to fixed temporal relationships and generation patterns. This formulation enables a single 1.3B-parameter model trained with a modest budget to unify diverse generation tasks and even outperform substantially larger models. Below, we evaluate extrapolation to longer rollouts and more players, and probe robustness to changes in the temporal positions of cached observations.

\begin{table*}[!t]
\centering
\small
\setlength{\tabcolsep}{3pt}
\begin{tabular}{lcccccccccccc}
\toprule
& \multicolumn{2}{c}{Single view, memory} & \multicolumn{3}{c}{$N{=}2$} & \multicolumn{3}{c}{$N{=}3$} & \multicolumn{3}{c}{$N{=}4$} \\
\cmidrule(lr){2-3}\cmidrule(lr){4-6}\cmidrule(lr){7-9}\cmidrule(lr){10-12}
Formulation & Rotation & Revisit & Sync & Memory & Cross & Sync & Memory & Cross & Sync & Memory & Cross \\
\midrule
Single-view AR & 13.46/.418 & 16.02/.204 & -- & -- & -- & -- & -- & -- & -- & -- & -- \\
Lockstep AR & 12.24/.466 & 15.90/.202 & \textbf{45.8} & 16.84/.238 & 44.4 & 40.5 & 16.20/.293 & 34.6 & 34.0 & 15.71/.328 & 27.8 \\
View-time AR & \textbf{14.56}/\textbf{.369} & \textbf{17.01}/\textbf{.164} & 45.6 & \textbf{17.77}/\textbf{.192} & \textbf{47.8} & \textbf{43.8} & \textbf{17.20}/\textbf{.235} & \textbf{40.2} & \textbf{39.8} & \textbf{16.66}/\textbf{.278} & \textbf{35.1} \\
\bottomrule
\end{tabular}
\vspace{-0.5em}
\caption{\textbf{View-time, single-view, and lockstep autoregression within the 20-second training range}, on the same backbone and data. Models use Self Forcing with detached historical KV. Single view: PSNR / LPIPS on returning to the start pose after one rotation (Rotation) and of same-pose frames in the first 20 seconds of revisit rollouts (Revisit). Two to four views: matched pixels ($\times10^3$) at the same time (Sync), PSNR / LPIPS of same-pose revisits (Memory), and matched pixels across views and time (Cross).}
\label{tab:inrange}
\vspace{-1em}
\end{table*}

\begin{figure}[!t]
\centering
\includegraphics[width=\linewidth]{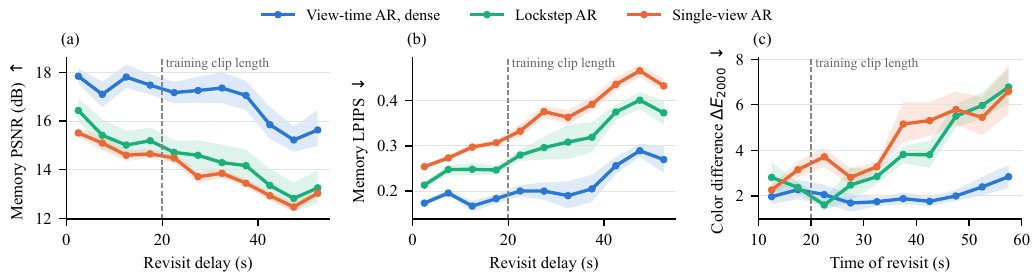}
\vspace{-1.4em}
\caption{\textbf{Drift over 60-second rollouts.} (a, b) Memory PSNR and LPIPS between frames at the same pose, by the delay between the two visits. (c) Color difference ($\Delta E_{2000}$) between frames at the same pose, by the time of the later frame. Mean over 12 rollouts per model; shaded regions are 95\% bootstrap confidence intervals, and the dashed line marks the 20-second training clips.}
\label{fig:drift}
\vspace{-1em}
\end{figure}

\paragraph{Length extrapolation.}
View-time autoregression keeps this advantage beyond the 20-second training clips.
On a 40-second double rotation, the second lap of the view-time model matches the first with 14.22~dB / 0.417, against 13.06~dB / 0.493 for single-view and 11.61~dB / 0.528 for lockstep autoregression, the same order as at the end of the first lap.
\cref{fig:drift} evaluates memory consistency over 60-second rollouts as a function of revisit delay, defined as the time elapsed between two visits to the same camera pose. The view-time model maintains nearly constant PSNR and LPIPS for delays of up to 40 seconds, twice the maximum training clip length, while both single-view and lockstep autoregression show declining memory consistency even at short delays.
The colors of revisited regions likewise stay stable for the view-time model over the whole minute, while single-view autoregression drifts toward yellow from about 35 seconds and lockstep autoregression brightens, most strongly after 45 seconds.

\paragraph{Player extrapolation.}
View-time autoregression also extrapolates in the number of views.
\Cref{tab:players} (top) compares the view-time and lockstep formulations distilled on two views only and generated with two to four views, each after equal distillation steps.
With two views, the two models are close, but from three views on the lockstep model loses much of its synchronization and most of its cross-view memory, keeping 66\% and 27\% of them at four views.
The view-time model degrades gradually and keeps 82\% of its synchronization and 64\% of its cross-view memory at four views.

\begin{table}[!t]
\centering
\small
\setlength{\tabcolsep}{3pt}
\begin{tabular}{lcccccc}
\toprule
& \multicolumn{3}{c}{Sync$\uparrow$} & \multicolumn{3}{c}{Cross-view memory$\uparrow$} \\
\cmidrule(lr){2-4}\cmidrule(lr){5-7}
Formulation & $N{=}2$ & $N{=}3$ & $N{=}4$ & $N{=}2$ & $N{=}3$ & $N{=}4$ \\
\midrule
\multicolumn{7}{l}{\emph{Distilled on two views}} \\
Lockstep & \textbf{46.3} & 38.2 & 30.5 & 44.1 & 17.3 & 11.8 \\
View-time & 46.2 & 42.5 & 38.1 & 47.5 & 36.7 & 30.2 \\
\midrule
\multicolumn{7}{l}{\emph{Distilled on two to four views (marginal DMD)}} \\
Lockstep & 45.8 & 40.5 & 34.0 & 44.4 & 34.6 & 27.8 \\
View-time (ours) & 45.6 & \textbf{43.8} & \textbf{39.8} & \textbf{47.8} & \textbf{40.2} & \textbf{35.1} \\
\bottomrule
\end{tabular}
\vspace{-0.5em}
\caption{\textbf{Player extrapolation and marginal DMD.} Models use Self Forcing with detached historical KV. Models are distilled on two views, or on two to four views, generated with two to four views after equal distillation steps. Matched pixels ($\times10^3$).}
\label{tab:players}
\end{table}

\paragraph{Probing extrapolation robustness.}
We probe how much each model relies on the temporal position of what it retrieves.
At the revisit of a 60-second rollout, we re-rotate the temporal RoPE channels of the cached keys of all frames older than five seconds, leaving the first frame, the recent frames, and the current chunk unchanged, and measure the revisit memory (\cref{tab:tshift}).
Moving distant history 20 or 40 seconds further into the past costs single-view autoregression about 2~dB and raises its LPIPS by 0.15, while lockstep autoregression loses 0.7 to 0.9~dB and view-time autoregression at most 0.2~dB, with an LPIPS increase five times smaller than that of single-view autoregression.
Randomly permuting the time positions of distant frames costs single-view autoregression 1.2~dB and lockstep autoregression 0.6~dB, but does not hurt view-time autoregression.
The attention mass of the revisit queries is distributed almost identically in the view-time and single-view models (current chunk 0.51 against 0.49, frames of the same region 0.23 against 0.22, recent frames 0.16 against 0.17, other history 0.10 against 0.11), so the two differ less in where they attend than in how much the result depends on the time index of the retrieved frames. We hypothesize that view-time training encourages robust and flexible use of cached context, with less reliance on fixed temporal relationships or generation patterns, supporting stronger synchronization and consistency as well as generalization to longer rollouts and more players.

\begin{table}[!t]
\centering
\small
\setlength{\tabcolsep}{3.2pt}
\begin{tabular}{lcccc}
\toprule
& & \multicolumn{2}{c}{Shifted back} & \\
\cmidrule(lr){3-4}
Formulation & Original & 20\,s & 40\,s & Permuted \\
\midrule
Single-view AR & 14.72/.350 & $-$2.1 / $+$.151 & $-$2.0 / $+$.160 & $-$1.2 / $+$.070 \\
Lockstep AR & 12.95/.384 & $-$0.9 / $+$.092 & $-$0.7 / $+$.086 & $-$0.6 / $+$.071 \\
View-time AR & 15.61/.311 & \textbf{$-$0.2} / \textbf{$+$.030} & \textbf{$-$0.0} / \textbf{$+$.028} & \textbf{$+$0.4} / \textbf{$-$.041} \\
\bottomrule
\end{tabular}
\vspace{-0.5em}
\caption{\textbf{Time positions of distant history.} Revisit PSNR / LPIPS at 55--60 seconds against the first visit (Original), and its change when the temporal positions of frames older than five seconds are shifted back by 20 or 40 seconds or randomly permuted.}
\label{tab:tshift}
\vspace{-1em}
\end{table}

\subsection{Ablations and Analysis}
\label{sec:ablation}

Our ablations cover depth-normalized camera control, camera injection, sparse view-time memory, frame selection, open-domain synchronized data, and marginal DMD.
We also compare the cost of sparse and full attention over rollout length, vary the number of selected frames at inference, and visualize which memory frames are retrieved and how they are attended to during a long single-view revisit and across two players.

\enlargethispage{\baselineskip}
\paragraph{Depth-normalized camera control.}
As noted in \cref{sec:data}, metric units are commonly used to align camera scales across datasets.
\Cref{fig:camnorm} shows that our depth-normalized translation better predicts image motion. We also ablate depth normalization to assess its effect on learned camera control accuracy.
Specifically, we train two bidirectional models on SyncOpenVid with the same schedule using our camera control module (\cref{sec:arch}), one with metric translation and one with depth normalization. In \cref{tab:camera}a, depth-normalized translation generally gives higher control accuracy.

\paragraph{Camera injection.}
\ours\ uses single-branch camera injection, into the queries and keys of the shared attention together with a modulation of its output, rather than through a separate camera attention branch, the dominant design in recent world models~\cite{sun2025worldplay,dreamx2026world,zhu2026sanawm,zhao2026minwm}; we compare with such a branch using projective positional encoding (PRoPE)~\cite{li2025cameras}.
With five-second two-view teachers, our design yields similar training loss to the dual-branch design on identical batches while needing far less computation (\cref{tab:camera}b), since it avoids a second attention over the view-time sequence.

\begin{table}[!t]
\centering
\small
\setlength{\tabcolsep}{3.5pt}
\begin{minipage}[t]{0.44\linewidth}
\centering
\begin{tabular}{lccc}
\toprule
(a) Translation & Flow$\downarrow$ & Rot.$\downarrow$ & Trans.$\downarrow$ \\
\midrule
Metric & $\times7.4$ & 2.18 & 0.088 \\
Depth-norm.\ (ours) & $\mathbf{\times3.0}$ & \textbf{2.01} & \textbf{0.061} \\
\bottomrule
\end{tabular}
\end{minipage}\hfill
\begin{minipage}[t]{0.54\linewidth}
\centering
\begin{tabular}{lccc}
\toprule
(b) Injection & Mean loss & TFLOPs$\downarrow$ & Infer.\ (s)$\downarrow$ \\
\midrule
Dual-branch PRoPE & 0.0694 & 656 & 336.6 \\
Single-branch (ours) & 0.0693 & \textbf{380} & \textbf{206.6} \\
\bottomrule
\end{tabular}
\end{minipage}
\vspace{-0.5em}
\caption{\textbf{Camera control.} (a) Flow: multiplicative spread of the background optical-flow magnitude around the prediction from the translation signal, on a subset of training scenes (\cref{fig:camnorm}) without training; rotation error in degrees and scale-aligned translation error relative to the commanded path, for bidirectional 5-second models. (b) Five-second two-view teachers trained on identical batches; mean training loss over the first 5K steps; TFLOPs per denoising forward; time per rollout on one A100 (40-step UniPC).}
\label{tab:camera}
\end{table}

\paragraph{Sparse view-time memory.}
We compare the memory quality and inference efficiency of our sparse view-time attention with full attention and with the sliding window used by Solaris and $\gamma$-World.
For the sliding window, the 24 most recent frames replace the 24 selected ones.
As shown in \cref{tab:memory}, our sparse view-time attention achieves memory comparable to full attention while being considerably more efficient.
The sliding window is about as efficient as ours, but without retrieval it sees only recent frames and its memory falls behind.
Retrieving from the complete history thus combines the quality of full attention with the cost of a sliding window.

\begin{table}[!t]
\centering
\small
\setlength{\tabcolsep}{2.6pt}
\begin{tabular}{lccccc}
\toprule
Memory & Sync$\uparrow$ & PSNR$\uparrow$ / LPIPS$\downarrow$ & Cross$\uparrow$ & Time (s) & Speedup \\
\midrule
Full attention & \textbf{39.8} & \textbf{16.66}/\textbf{.278} & \textbf{35.1} & 52.85 & 1.00$\times$ \\
Sliding window & 37.3 & 13.94/.390 & 29.7 & 32.97 & 1.60$\times$ \\
Sparse (ours) & 38.8 & 16.43/.290 & 34.5 & 33.82 & 1.56$\times$ \\
\bottomrule
\end{tabular}
\vspace{-0.5em}
\caption{\textbf{Sparse view-time memory} with four views of 20 seconds. Sync and cross-view memory: matched pixels ($\times10^3$); memory: PSNR / LPIPS of same-pose revisits. Time: whole rollout on one B200 GPU, timed with the final \ours\ model.}
\label{tab:memory}
\end{table}

\begin{figure}[!t]
\centering
\includegraphics[width=0.75\linewidth]{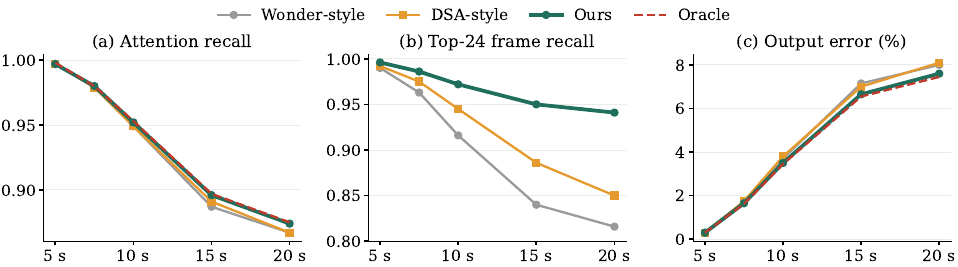}
\vspace{-0.2em}
\caption{\textbf{Frame selection} at $K{=}24$ as the sequence grows. (a) Attention recall: share of the dense attention mass kept by the selected frames. (b) Top-24 frame recall: share of the oracle's top-24 frames that each selector also selects. (c) Relative $\ell_2$ error of the sparse attention output against dense attention.}
\label{fig:selector}
\vspace{-1em}
\end{figure}

\paragraph{Frame selector architecture.}
We compare our frame selector with an indexer in the style of DeepSeek Sparse Attention (DSA)~\cite{deepseek2025v32} and with the retrieval of Wonder~\cite{xu2026wonder}.
The DSA-style indexer adds new query and key projections trained from scratch and scores each frame by a weighted sum of ReLU-gated query--key products, whereas our selector applies new identity-initialized projections to the block's queries and keys and scores frames by softmax attention.
Wonder retrieves memory by a parameter-free similarity between pooled queries and keys.
All three select $K{=}24$ frames and are measured against an oracle that selects frames by their true attention mass, as the sequence grows from 5 to 20 seconds.
Our selector retrieves more of the oracle's top-24 frames as the rollout grows (\cref{fig:selector}b).
At 20 seconds, frame recall is about 94\%, compared with 85\% for the DSA-style indexer and 82\% for Wonder-style retrieval.
At this length, our selector retains slightly more attention mass and has lower attention-output error than both baselines.

\begin{figure}[!t]
\centering
\begin{minipage}[t]{0.5\linewidth}
\vspace{0pt}\centering
\includegraphics[height=0.4502\linewidth]{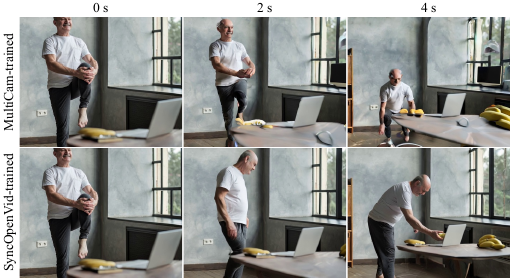}
\vspace{-0.2em}
\caption{\textbf{Effect of open-domain synchronized data.} Same image and prompt (\emph{``\ldots\ steps to the table, bends down and picks up a banana''}) while the camera pulls back.}
\label{fig:data_ablation}
\end{minipage}\hfill
\begin{minipage}[t]{0.44\linewidth}
\vspace{0pt}\centering
\includegraphics[width=0.82\linewidth]{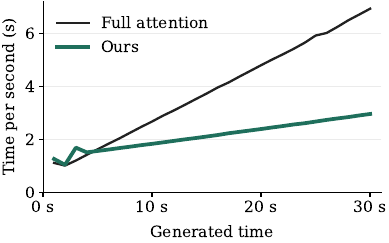}
\vspace{-0.2em}
\caption{\textbf{Generation cost over time.} Time per second of four views over a 30-second rollout of the final \ours\ model on one B200, with full and sparse attention.}
\label{fig:efficiency}
\end{minipage}
\end{figure}

\paragraph{Open-domain synchronized data.}
We compare 5-second bidirectional teachers trained on MultiCamVideo and on SyncOpenVid.
On 100 randomly sampled open-domain images and prompts, SyncOpenVid improves imaging quality from 0.609 to 0.625 and the ViCLIP similarity between prompt and video from 22.0 to 24.5, confirming better visual quality and prompt following in open domains.
As shown in \cref{fig:data_ablation}, when asked to step to the table and pick up a banana, the MultiCam-trained teacher only squats in place, close to the in-place motions of its training data, whereas the SyncOpenVid-trained teacher walks to the table and picks up the banana, and the content revealed as the camera pulls back is more plausible.
This demonstrates that open-domain synchronized data is crucial for generalizing to open-domain prompts and scenes beyond the motions seen in rendered data.

\paragraph{Marginal DMD.}
Marginal DMD improves the lockstep formulation as well as our view-time formulation.
In \cref{tab:players}, both are distilled either on two views alone or with marginal DMD over two to four views.
The largest gains are in cross-view memory at three and four views.
With marginal DMD, the view-time model leads in cross-view memory at every number of views and in synchronization from three views on.
At four views, even the view-time model distilled on two views alone synchronizes the players better than the lockstep model with marginal DMD.
This suggests that marginal distribution matching over pairs of views is a reasonable approximation to matching the joint distribution over all views.

\paragraph{Cost over rollout length.}
The cost of dense attention grows with the number of views times the duration, while sparse attention reads a constant $K{=}24$ memory frames per chunk.
As \cref{fig:efficiency} shows, the time to generate each second of four views grows quickly with full attention but only slowly with sparse attention.
In the first few seconds, the whole memory still fits into the fixed and selected frames, and the first routing adds a one-time setup, so sparse attention is briefly slower until about 5 seconds.
The speedup therefore grows with the sequence length, from 1.17$\times$ with four views of 10 seconds to 1.56$\times$ at 20 seconds and 1.86$\times$ at 30 seconds, and at 20 seconds the last second of each view is generated about 2$\times$ faster.
The attention itself is 5 to 15 times faster; the end-to-end gain is smaller because the feed-forward layers and cross-attention are unchanged and the selector adds its own cost.
With a compact memory layout, the sparse model needs only about 4\% more GPU memory than dense attention (96.8 against 93.4~GiB at the peak for four views of 30 seconds).
We report the deployment setup and measured throughput in \cref{sec:realtime}.

\paragraph{Number of selected frames.}
We vary the number of selected frames $K$ at inference on the final \ours\ model, keeping the fixed set unchanged.
As shown in \cref{tab:topk}, memory improves markedly from $K{=}6$ to $K{=}24$ and changes little beyond it, while each doubling of $K$ adds generation time.
We therefore use $K{=}24$ in all other experiments, as a trade-off between memory quality and generation time for both single-view and multi-view generation.

\begin{table}[!t]
\centering
\small
\setlength{\tabcolsep}{2.4pt}
\begin{tabular}{lccccccccc}
\toprule
 & \multicolumn{2}{c}{Single view} & \multicolumn{4}{c}{Four views} & & \\
\cmidrule(lr){2-3}\cmidrule(lr){4-7}
$K$ & Rotation$\uparrow$ & Revisit$\uparrow$ & Sync$\uparrow$ & PSNR$\uparrow$ / LPIPS$\downarrow$ & Same$\uparrow$ & Cross$\uparrow$ & Time (s) & Speedup \\
\midrule
6 & 15.60/.339 & 17.36/.272 & 43.0 & 17.86/.211 & 55.6 & 46.3 & 30.45 & 1.74$\times$ \\
12 & 16.11/.310 & 17.63/.258 & 43.8 & 18.23/.197 & 57.6 & 47.5 & 31.43 & 1.68$\times$ \\
24 & \textbf{16.32}/.303 & 18.13/.236 & 44.8 & 18.30/.195 & 59.3 & 49.2 & 33.82 & 1.56$\times$ \\
48 & 16.23/\textbf{.300} & \textbf{18.17}/\textbf{.234} & \textbf{45.3} & \textbf{18.50}/\textbf{.191} & \textbf{59.7} & \textbf{49.3} & 37.97 & 1.39$\times$ \\
\bottomrule
\end{tabular}
\vspace{-0.5em}
\caption{\textbf{Number of selected frames $K$} at inference, with the final \ours\ model. Single view: memory PSNR / LPIPS between the two laps of a double rotation (Rotation) and of 60-second revisits (Revisit). Four views: matched pixels ($\times10^3$) between views (Sync), same-pose revisit memory (PSNR / LPIPS), and matched pixels between frames that look at the same region, within the same view (Same) or across views (Cross). Time and speedup over full attention: four 20-second views on one B200.}
\label{tab:topk}
\end{table}

\begin{figure*}[!t]
\centering
\includegraphics[width=\textwidth]{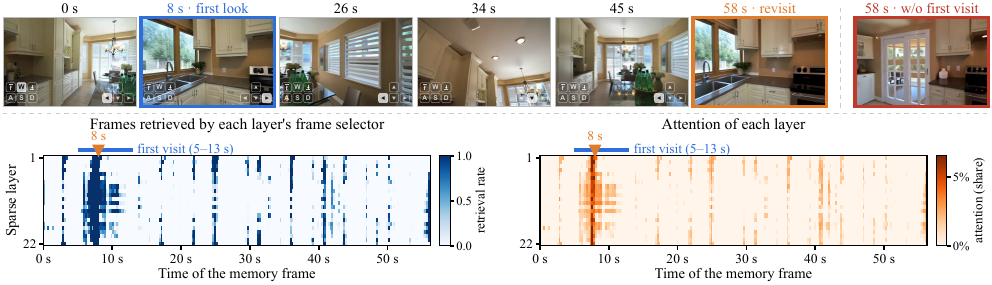}
\vspace{-1.5em}
\caption{\textbf{Retrieval and attention over a 60-second revisit.} Top: one rollout, in which the camera looks at the sink at 8 seconds, wanders with it out of view, and returns to the same pose at 58 seconds; keyboards show the keys held until the next shown frame. The last frame is the same rollout at 58 seconds when the first visit (5 to 13 seconds) is removed from all sparse layers during the revisit. Bottom: for the query frame at 58 seconds, the rate at which the frame selector of each sparse layer retrieves each memory frame (left) and the share of each layer's attention it receives (right), averaged over 25 rollouts. The recent frames and the query's own chunk, which are always read, are not shown.}
\label{fig:retrieval}
\vspace{-1em}
\end{figure*}

\paragraph{Retrieval and attention over a long-range revisit.}
With the final \ours\ model, we visualize which memory frames the frame selector retrieves and how the model attends to the retrieved frames on 60-second single-view revisit trajectories.
All trajectories follow a fixed timing, in which the camera first turns to and looks at a target at 8 seconds, then wanders for about 50 seconds without seeing the target again, and returns to the same pose at 58 seconds, so that the model has to retrieve and use the frames around 8 seconds to keep the revisited content consistent.
As the top row of \cref{fig:retrieval} shows, the rollout stays consistent with the first frame throughout the 60 seconds, and the revisit at 58 seconds reproduces the view seen 50 seconds earlier.
Below, we average the retrieval and attention of the query frame at 58 seconds over 25 rollouts covering several scenes, turning directions, and noise seeds.
Among the memory frames that are not always read, both the frame selector and the attention focus most on the frames around 8 seconds. The frames from 7.5 to 8 seconds are retrieved by every sparse layer in every rollout, more often than any other frame, and the first visit from 5 to 13 seconds is retrieved about six times as often as other history frames. The attention concentrates on the same frames, so the first visit receives 23\% of the attention, about twice as much as all other history frames together, while the recent frames and the query's own chunk, which are always read, receive most of the rest.
To verify that these frames are actually needed, we rerun the rollout identically up to 55 seconds and then remove the first visit from all sparse layers. The revisit then hallucinates a glass door in place of the sink and the window (\cref{fig:retrieval}, top right), and the PSNR between the first look and the revisit drops from 15.6 to 13.6~dB, indicating that the model retrieves the relevant frames from 50 seconds earlier and relies on them to keep the revisited content consistent with the first look.

\begin{figure*}[!t]
\centering
\includegraphics[width=\textwidth]{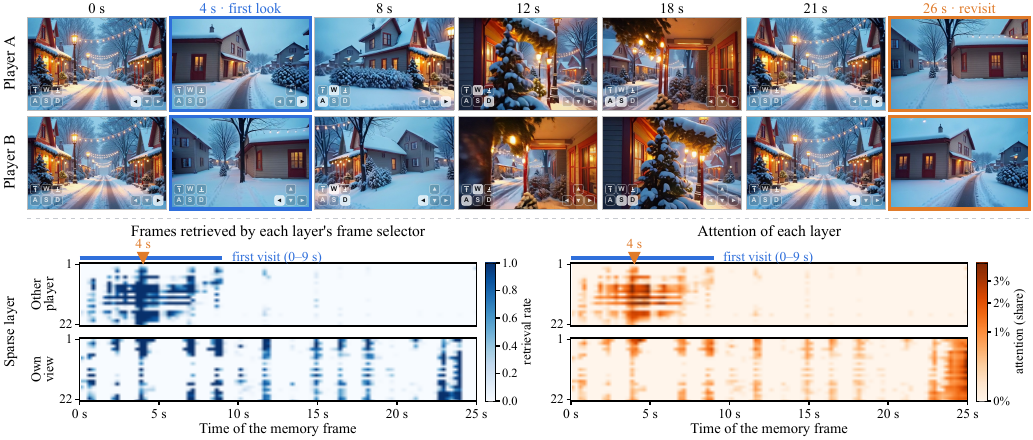}
\vspace{-1.5em}
\caption{\textbf{Cross-view retrieval and attention over a two-player rollout.} Top: one rollout; each player looks at its own target at 4 seconds (first look), walks without seeing either target, and turns at 26 seconds to the target of the other player (revisit); keyboards show the keys held until the next shown frame. Bottom: for the query frame at 26 seconds, the per-layer retrieval rate (left) and attention share (right) over the frames of the other player and of the player's own view, averaged over 48 queries. The bar marks the other player's first visit (0 to 9 seconds) and the marker its first-look frame. Always-read frames are not shown.}
\label{fig:xvret}
\vspace{-1em}
\end{figure*}

\paragraph{Retrieval and attention across views.}
We visualize retrieval and attention of the final \ours\ model on 30-second two-player rollouts, in which a region seen by only one player can be recovered only from that player's history (\cref{fig:xvret}).
Each player looks at its own target at 4 seconds and turns back, walks within its own half of the scene without seeing either target, and at 26 seconds turns to the target of the other player.
In the example, both revisits reproduce the house that the other player saw at 4 seconds, and the corner of the house that one player sees at 12 seconds appears in the view of the other at 18 seconds, with the same tree, lamps, and porch.
For the first revisit frame, averaged over 24 rollouts in 12 scenes and both players, about 11 of the 24 frames that each sparse layer selects come from the other player, almost all from its first visit (0 to 9 seconds), when it turns to its target and back.
The first-look frame at 4 seconds is selected in 93\% of cases, whereas the frames of the other player after 10 seconds are almost never selected.
The attention follows the selection: the frames of the other player receive 16\% of it, almost all within the first visit.
This shows that the model reliably retrieves the other player's observations, which maintains global consistency across players.
\FloatBarrier

\section{Related Works}
\label{sec:relatedwork}

\paragraph{Single-player world models and memory.} Autoregressive video world models render a world for one observer as it moves the camera or acts~\cite{parkerholder2024genie2,ball2025genie3,he2025cameractrl2,he2025matrixgame2,sun2025worldplay,hong2025relic,xu2026wonder,zhu2026sanawm,dreamx2026world}, and they keep revisited places consistent through some form of memory~\cite{duan2026liveworld,chen2026hybridmemory}; games have long served as a testbed for learning such interactive simulation from video~\cite{bruce2024genie,valevski2025gamengen,yu2025gamefactory,li2025gamecraft}.
One line keeps past frames as context and retrieves them by field-of-view overlap~\cite{yu2025cam}, by pose and time~\cite{xiao2025worldmem}, or by the surfels they observed~\cite{li2025vmem}; another conditions generation on renderings of a 3D reconstruction or spatial memory of the history~\cite{ren2025gen3c,wang2026anchorweave,zhao2026geostream,huang2025voyager,zhao2025spatia}, whose reconstruction errors then propagate into generation.
RELIC~\cite{hong2025relic} stores compressed, camera-tagged latents of the whole history in the KV cache, and Wonder~\cite{xu2026wonder} keeps the full-resolution cache while attending to a constant number of chunks chosen by pooled query--key similarity.
Mixture of Contexts~\cite{cai2025moc} treats long-video generation as retrieval with a learned sparse router, and other work compresses or learns to retrieve the cached history~\cite{zhang2025framepack,yi2026worldkv,hu2026retrievalwm}.
These models remember what one observer has seen.
In \ours, the evidence that a new chunk must agree with may lie in another view and at another time, so we keep the history of all views in one memory and learn to select frames from it with a selector distilled from the model's own attention.

\paragraph{Multiplayer world models.}
\looseness=-1 Extending world models to several observers has attracted rapid interest, mostly within one game or simulator where synchronized views can be recorded~\cite{enigma2025multiverse,ye2026worldcast,grieve2026agora2,hu2026multiplayerrae,wu2025icworld,li2026overseer}.
Solaris~\cite{savva2026solaris} builds a two-player Minecraft model whose players' tokens share self-attention at every step, within a short sliding window, and $\gamma$-World~\cite{liu2026gammaworld} exchanges information across players efficiently through a few sparse hub tokens.
WorldWeaver~\cite{mo2026worldweaver} streams several agents autoregressively and carries a shared world state in registers updated after every chunk.
Other models carry a shared state across players~\cite{wu2026multiworld,cai2026mass,zhao2026khora,po2026multigen}, and camera-controlled shared worlds have also been studied~\cite{sun2026prisma,zhu2026shareverse,chung2026meworld,hu2026metaworld,xu2026consistworld}.
These models advance all views together and couple them through a dedicated structure.
\ours\ instead generates one chunk of one view at a time from a shared memory, which keeps the per-step network independent of the number of views, lets a two-view teacher distill a four-view student, and lets the same model serve single-player and source-video-based settings.

\paragraph{Video re-rendering and multi-view video generation.}
Video re-rendering models reshoot a given video along a new camera path, conditioning on the source through a separate input~\cite{bai2025recammaster,vanhoorick2024cameradolly,vanhoorick2026anyview} or on renderings of a 4D reconstruction~\cite{zhang2025recapture,yu2025trajectorycrafter,wang2026epic,lin2026vista4d}, and PlenopticDreamer~\cite{fu2026plenoptic} extends re-rendering to several consistent takes by retrieving previously generated videos.
InSpatio-World~\cite{team2026inspatio} and Wonder~\cite{xu2026wonder} support streaming source-video-based exploration.
Multi-view video generators synthesize synchronized views of one dynamic scene~\cite{kuang2024cvd,bai2025syncammaster,xu2024cavia}, and 4D generators produce multi-view videos of a dynamic object or scene from a monocular video~\cite{xie2024sv4d,wu2025cat4d}.
MV-Forcing~\cite{fiebelman2026mvforcing} generates long multi-view videos view by view with a recurrent 3D state, mostly with static cameras.
We use 3D-guided re-rendering models as data engines, and in \ours\ a given video is simply a view that is already in the memory.

\paragraph{Autoregressive video diffusion and distillation.}
Diffusion Forcing~\cite{chen2024diffusionforcing} trains with independent noise levels per frame for causal generation, and distribution matching distillation~\cite{yin2024dmd,yin2024dmd2} turns a bidirectional model into a causal few-step generator~\cite{yin2025causvid}.
Self Forcing~\cite{huang2025selfforcing} trains on cached rollouts of the generator itself to close the gap between training and inference, and follow-up work extends this line to longer and interactive generation~\cite{song2025historyguided,cui2025selfforcingpp,yang2025longlive,liu2025rollingforcing,zhu2026causalforcing,lin2025aapt}.
Self-gradient forcing~\cite{zhuang2026selfgradient} further lets the loss supervise the KV cache that earlier chunks write, instead of treating the cached history as fixed, and AnyFlow~\cite{gu2026anyflow} learns flow maps between arbitrary noise levels for any-step causal generation.
Our recipe follows this path from a bidirectional teacher to a causal few-step student and extends it to the view-time grid, with a teacher that covers fewer views than the student.

\section{Discussion and Conclusion}
\label{sec:conclusion}

\paragraph{Limitations.}
Our current implementation uses camera poses as the interactive control signal. Extending \ours\ to keyboard-driven actions and prompt or style changes during generation is a natural direction that can build on existing conditioning mechanisms in the view-time framework. Our synchronized real-world training data are produced by re-rendering models and inherit their failure modes. Higher-quality multi-view recordings and broader coverage of application-specific data, including game and synthetic environments, could further improve consistency and support richer interactions. The cached memory grows linearly with the rollout length and the number of views. Our experiments use a 1.3B-parameter backbone and a modest training budget, leaving the benefits of larger backbones and longer training unexplored. The results show that view-time autoregression can support unified generation and strong memory even at this scale, motivating its extension to larger, more capable video models.

\paragraph{Conclusion.}
We presented \ours, a real-time video world model that serves single-player and multiplayer camera-controlled exploration from images or videos with the same weights.
\ours\ generates the next chunk of any view from a shared memory of all given and generated chunks, so the settings differ only in which views are given and in the order of the rest.
Synchronized data re-rendered from real-world videos and depth-normalized cameras make this formulation trainable in open domains, sparse view-time attention keeps the growing memory affordable, and marginal DMD lets a two-view teacher distill a four-view student.
The resulting 1.3B-parameter model keeps up to four views synchronized and consistent over 20 seconds in real time, and its single-player memory ranks among the best world models.
We hope that treating views as another axis of autoregression helps world models move from one observer to many.

\clearpage
\newpage
\bibliographystyle{assets/plainnat}
\bibliography{paper}

\end{document}